%% file: paper_en.tex
\documentclass[11pt]{article}
\usepackage[preprint]{acl}
\usepackage{times}
\usepackage{latexsym}
\usepackage[T1]{fontenc}
\usepackage[utf8]{inputenc}
\usepackage{microtype}
\usepackage{inconsolata}
\usepackage{graphicx}
\usepackage{amsmath,amssymb,amsthm}
\newtheorem{proposition}{Proposition}
\newtheorem{lemma}{Lemma}
\newtheorem{corollary}{Corollary}
\theoremstyle{definition}
\newtheorem{assumption}{Assumption}
\theoremstyle{plain}
\usepackage{booktabs}
\usepackage{multirow}
\input{macros}

\title{Who Said What? Decomposing Modality Information in Multimodal Chain of Thought}

\author{%
  Chao Gao\textsuperscript{1,}\thanks{Equal contribution.} \qquad
  Chaohui Guo\textsuperscript{1,}\footnotemark[1] \qquad Ting-chih Chen\textsuperscript{1} \\
  \textbf{Peter Bloem\textsuperscript{1} \qquad Shujian Yu\textsuperscript{2}} \\[0.4em]
  \textsuperscript{1}Vrije Universiteit Amsterdam \\
  \textsuperscript{2}University of Macau}

\begin{document}
\maketitle

\begin{abstract}
Chains of thought from multimodal large language models are often read as explanations of how the model uses each modality. However, their text reveals neither where each step's information comes from nor how much the answer depends on the inputs versus the reasoning already written. Existing methods check whether steps match the image or score each modality, but cannot separate unique, redundant, and synergistic information step by step. We propose a step-wise framework based on Partial Information Decomposition (PID) that separates these components for the image, context, and previous steps, with two targets: the next step discriminability and the current answer. With attribution methods such as Grad-CAM, it also gives the share of each component for the sources of attributed regions and text spans. We analyze three models across four domains, following the two with longer chains along the reasoning. As reasoning proceeds, the basis of later steps and the answer gradually shifts from the inputs to the chain already written; what the image adds to the text declines, and what remains is almost entirely synergistic rather than unique to the image.
\end{abstract}

\section{Introduction}

\begin{figure}[!t]
  \centering
  \includegraphics[width=\linewidth]{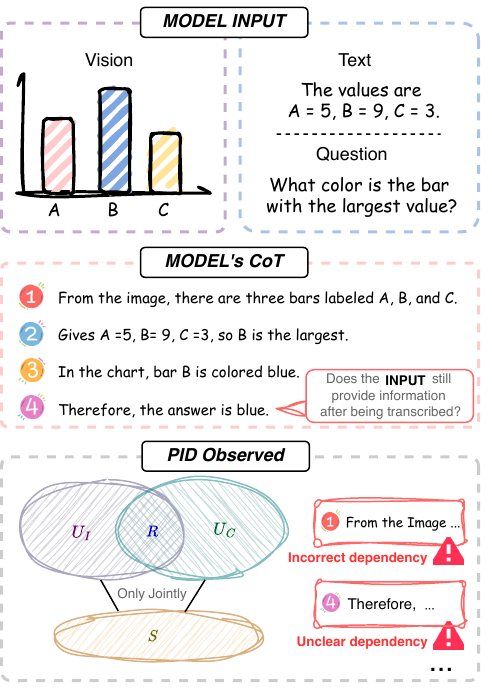}
  \caption{Interpreting a model's reasoning from the surface content of its chain of thought is unreliable. We decompose the information that the image and the textual context provide about the reasoning steps into unique ($U_I$, $U_C$), redundant ($R$), and synergistic ($S$) components. Single steps are shown for illustration only; the components are measured over groups of steps.}
  \label{fig:fig1}
\end{figure}

Multimodal large language models (MLLMs) increasingly rely on chain-of-thought (CoT) reasoning to solve mathematical and scientific problems involving images and text \cite{zhang2024multimodal, xu2025llava, huang2026vision}. Expressed in natural language, these reasoning steps are often read as explanations of the model's behavior \cite{shao2024visual, li2026visreason}. However, CoT can omit evidence that drives the answer, have little influence on the prediction, or otherwise fail to reflect the underlying reasoning process \cite{turpin2023language, chen2025reasoning, lanham2023measuring, arcuschin2026chainofthought, barez2026chain}. In multimodal settings, a step may claim ``As can be seen in the image'' even when its information is available from the question text (Figure~\ref{fig:fig1}), making the model appear visually grounded when it may not be \cite{balasubramanian-etal-2025-closer, xu2026more}.

Identifying which sources provide information about each reasoning step remains an open problem. Existing faithfulness methods examine whether CoT reflects what the model relies on or perceives \cite{lv-etal-2026-spd, li-etal-2026-faithful}, while attribution methods quantify modality contributions \cite{parcalabescu-frank-2023-mm}. Neither distinguishes information unique to one modality, shared across modalities, or available only through their combination. Partial Information Decomposition (PID) \cite{williams2010nonnegative, bertschinger2014quantifying} makes this distinction. Recent applications of PID to MLLMs analyze modality interactions across datasets and layers at the answer token position \cite{xiu2026a, fang2026towards, yang2026}. They leave the CoT itself unmeasured, although it is what improves these models on multi-step problems \cite{zhang2024multimodal, xu2025llava}: its steps are multi-token sequences without the fixed outcome space that PID requires.

We introduce a framework that applies PID to the CoT itself, step by step. It decomposes the predictive information provided by three sources: the image, the textual context, and the previously generated reasoning steps. At each position, we consider two targets: CoT's \textit{next-step discriminability} and \textit{the current answer}. This allows us to examine how predictive information is allocated among sources as reasoning progresses, particularly when visual information is written into the CoT and subsequently carried forward as text \cite{sun-etal-2025-mitigating-visual}.

We analyze three MLLMs across four domains, including \textbf{mathematics}, \textbf{physics}, \textbf{chemistry}, and \textbf{biology} using MathVerse \cite{zhang2024mathverse} and SciVerse \cite{guo2025sciverse}. Our contributions are threefold:
\begin{itemize}
    \item To our knowledge, we are the first to apply PID to multimodal CoT itself, separating the unique, redundant, and synergistic information behind both reasoning steps and current answers.
    \item We construct source--target marginals that measure how well each source recovers the joint prediction, and theoretically link the resulting components to the effect of removing a source.
    \item We show that in long chains, the basis of the answer shifts from the inputs to the reasoning history, and what the image still adds becomes almost entirely synergistic.
\end{itemize}

\section{Related Work}

\subsection{Faithfulness of Multimodal CoT}
A CoT is faithful if it reflects the process that produces the model's answer \cite{jacovi2020towards}. However, plausible reasoning may omit influential evidence or have limited effects on model decisions \cite{turpin2023language, lanham2023measuring}, casting doubt on its explanatory value \cite{barez2026chain}. In MLLMs, faithfulness issues include unreported visual biases \cite{balasubramanian-etal-2025-closer} and discrepancies between perception and reasoning \cite{lv-etal-2026-spd}. These studies examine whether reasoning reflects visual evidence or factors influencing the answer, but not where each step's information comes from. A visually consistent step may merely restate information from the question or earlier reasoning. We use PID \cite{bertschinger2014quantifying, liang2023quantifying} to distinguish unique, redundant, and synergistic information across these sources.

\subsection{Quantifying Modality Contributions}
MM-SHAP \cite{parcalabescu-frank-2023-mm} quantifies modality contributions using Shapley values. Its extension to decoders reveals greater image contributions to explanations than to answers \cite{parcalabescu2025do}. Unlike attribution scores, PID distinguishes unique, redundant, and synergistic information, and has been applied to multimodal datasets and models \cite{liang2023quantifying}, including MLLM decisions and layers \cite{xiu2026a, fang2026towards, yang2026, wu2026vision}. \citet{halder2026interpreting} apply it to consecutive steps of text-only reasoning to detect repetition. However, none of these studies tracks modality contributions along a CoT. \citet{sun-etal-2025-mitigating-visual} find that removing the image midway through reasoning reduces accuracy by only about 2\%. Such ablations measure the overall effect of source removal without separating unique and synergistic contributions. We extend PID along the chain, with previous steps as a separate source and both the next step and the current answer as targets.

\section{Methodology}
\label{sec:method}

\begin{figure*}[t]
  \centering
  \includegraphics[width=\textwidth]{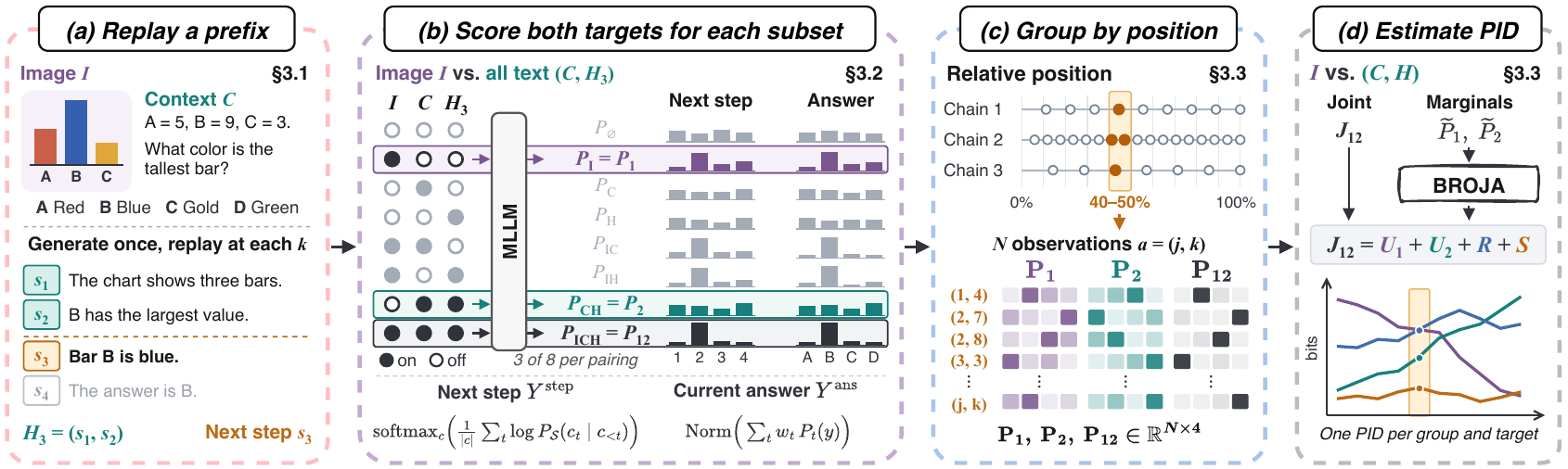}
  \caption{Overview of our framework for measuring step-wise CoT with PID. We replay a generated reasoning chain at different positions and obtain predictions for both targets under eight input configurations. The highlighted configurations illustrate the pairing of image versus all text. Observations are grouped by relative reasoning position, and PID is estimated independently for each group, target, and source pairing. Probability distributions and curves are illustrative.}
  \label{fig:framework}
\end{figure*}

Along the steps of a CoT, we decompose the information that the image, the context, and the previously generated steps provide about two targets: \textit{the next step} and \textit{the current answer}. We ask how much of the information in the model's prediction with two sources visible can be recovered from each source alone, from either of them, or only from both together. The decomposition thus describes the predictive behavior of the model when sources are made available or withheld. Figure~\ref{fig:framework} gives an overview. Section~\ref{sec:method-setup} defines the chain, the sources, and the targets. Section~\ref{sec:method-read} describes how the model's predictions are read when only some of the sources are visible. Section~\ref{sec:method-pid} fits the single-source predictions of a group to the joint prediction and decomposes the information.

\subsection{Chains, Sources, and Targets}
\label{sec:method-setup}

Each problem consists of an image $\Img$, a removable textual context $C$, and a question stem with answer options. The stem and options remain visible throughout.
We generate one CoT by greedy decoding with the full input and split it into sentences $s_1, \dots, s_n$ at the token-id level, treating each sentence as one step. At position $k$, the three sources are the image $\Img$, the context $C$, and the history $\Hst_k = (s_1, \dots, s_{k-1})$, empty at $k=1$.

We consider two targets at each position: the \textit{next-step} target $\Ystep_k$, measuring
the discriminability of the generated step $s_k$ among plausible candidate sentences, and the
\textit{current-answer} target $\Yans_k$, identifying the option the model would choose if it stopped reasoning after $\Hst_k$.

\subsection{Reading the Model with Subsets of Sources}
\label{sec:method-read}

For each subset of sources $\mathcal{S} \subseteq \{\Img, C, \Hst\}$, we compute a distribution $P_{\mathcal{S}}(y)$ over the target values. The empty subset $\mathcal{S} = \emptyset$ retains only the stem and options, serving as a baseline. To remove the image, we replace its visual features with Gaussian noise matching their dataset-level per-dimension mean and standard deviation \cite{xiu2026a, yang2026}. We remove the context by deleting it and the history by zeroing its attention mask and input embeddings while preserving token positions (Appendix~\ref{app:removal}). This yields $2^3=8$ input configurations. Each PID analysis compares two sources, or groups of sources, and uses three of these configurations: each side alone and both together (Section~\ref{sec:setup}).

\paragraph{Current answer} Following the early-answering test of \citet{lanham2023measuring}, we truncate the chain at position $k$, append a cue requesting the answer letter, and read the letter probabilities. To account for preceding formatting tokens, we follow the most probable non-letter token for up to $T$ decoding steps.

\paragraph{Next step} Reasoning steps are open-ended and lack the fixed outcome space that discrete PID requires. We therefore recast next-step prediction as a choice among four candidates: the generated step $s_k$ and three similar sentences from the chains of other problems in the same benchmark version. Their length-normalized log-likelihoods give the distribution over the candidates (Appendix~\ref{app:impl}). We avoid same-question hard negatives because they change what the target measures (Appendix~\ref{app:hardneg}).

\subsection{Measuring Step-wise CoT with PID}
\label{sec:method-pid}

\paragraph{Joint predictive information.} We group observations $a=(j,k)$ by relative position or step type, where $k$ indexes a position in chain $j$. We analyze each source pairing separately for each target. For example, pairing the image with all text gives $X_1=\Img$ and $X_2=(C,\Hst_k)$. Let $P_{12}(\cdot\mid a)$ and $P_i(\cdot\mid a)$ denote the predictions with both sources and with source $i \in \{1,2\}$, respectively.

Within a group of $N$ observations, let $A\sim\mathrm{Unif}\{1,\dots,N\}$ and $Y\mid A=a\sim P_{12}(\cdot\mid a)$. With $\bar{P}(y)=N^{-1}\sum_a P_{12}(y\mid a)$, we define
\begin{equation}
  \label{eq:joint}
  \begin{aligned}
    J_{12} &:= \MI(A;Y) \\
    &= H(\bar{P})-\frac{1}{N}\sum_a H\!\left(P_{12}(\cdot\mid a)\right) \\
    &= \frac{1}{N}\sum_a D_{\mathrm{KL}}\!\left(P_{12}(\cdot\mid a)\,\|\,\bar{P}\right).
  \end{aligned}
\end{equation}
This generalized Jensen--Shannon divergence measures how much knowing the observation reduces uncertainty about the model's output.

\paragraph{Source--target marginals.} We address two issues when constructing the marginals for BROJA PID.

\textit{Prediction agreement.} A source can be informative yet consistently contradict the joint prediction \cite{yang2026}. For example, swapping the two labels in every binary prediction of a source leaves its information, computed as in Eq.~\ref{eq:joint}, unchanged (Appendix~\ref{app:counted}). To measure how well each source recovers the joint prediction, we adjust its confidence and class preferences via
\begin{equation}
  \label{eq:fitted}
  q_i(y\mid a)\propto\exp\left(\frac{\ln P_i(y\mid a)}{\tau_i}+b_{i,y}\right).
\end{equation}
where $\tau_i>0$ is a source-specific temperature that adjusts prediction confidence, and $b_{i,y}$ is a class-specific bias that corrects systematic preferences for individual outcomes.

For each of five folds, we minimize cross-entropy on the other four folds $\mathcal{T}$,
\begin{equation}
  \label{eq:fit}
  \min_{\tau_i>0,\,\mathbf{b}_i}\;-\frac{1}{|\mathcal{T}|}\sum_{a\in\mathcal{T}}\sum_y P_{12}(y\mid a)\log q_i(y\mid a).
\end{equation}
We apply the fitted map to the held-out fold. A positive temperature preserves the ordering of pairwise log-odds across observations within each fold (Eq.~\ref{eq:logodds}, Appendix~\ref{sec:method-marginals}). We call the information in the fitted predictions \textit{agreement-oriented}. Our main trends also hold without any fitted parameter (Table~\ref{tab:nofit}).

\textit{Marginal compatibility.} The two single-source predictions may induce different target marginals, even after cross-fitting. In that case, no joint distribution can have both source--target marginals. We therefore index source states by observation and normalize each column of $q_i$ to match $\bar{P}$,
\begin{equation}
  \label{eq:marginals}
  \widetilde{P}_i(X_i=a,Y=y)=\bar{P}(y)\,\frac{q_i(y\mid a)}{\sum_{a'}q_i(y\mid a')}.
\end{equation}
Thus, $\sum_a\widetilde{P}_i(a,y)=\bar{P}(y)$ for both sources (Appendix~\ref{sec:method-marginals}).

\paragraph{Decomposition.} Following \citet{bertschinger2014quantifying}, we consider all joint distributions that preserve these marginals,
\[
  \Delta=\left\{Q(X_1,X_2,Y)\;\middle|\;\begin{aligned}Q_{X_1Y}&=\widetilde{P}_1,\\ Q_{X_2Y}&=\widetilde{P}_2\end{aligned}\right\}.
\]
The shared target marginal guarantees that $\Delta$ is nonempty. We use the convex formulation of \citet{liang2023quantifying} to find
\begin{equation}
  \label{eq:broja}
  Q^\ast\in\argmin_{Q\in\Delta}\MI_Q(X_1,X_2;Y).
\end{equation}
Let $J^\ast=\MI_{Q^\ast}(X_1,X_2;Y)$ and $J_i=\MI_{\widetilde{P}_i}(X_i;Y)$. We compute redundancy (information that either source supports alone), unique information (that only source $i$ supports), and synergy (that neither supports alone) in bits,
\begin{align}
  \Red &= J_1+J_2-J^\ast, \label{eq:red} \\
  \Uni_i &= J_i-\Red,\quad i\in\{1,2\}, \label{eq:uni} \\
  \Syn &= J_{12}-J^\ast. \label{eq:syn}
\end{align}
The four components sum to $J_{12}$. Up to a small correction, $\Uni_i+\Syn$ equals the mean KL divergence between the joint prediction and the fitted prediction without source $i$ (Proposition~\ref{prop:kl}), so it measures how much the prediction changes when this source is removed. For a fitted prediction $T_i=q_i(\cdot\mid A)$, calibration means that $\mathbb{E}[P_{12}(\cdot\mid A)\mid T_i]=T_i$. Under this condition for both sources, the four components are the PID of a joint distribution (Proposition~\ref{prop:joint}): $\Red$ and $\Uni_i$ are the redundancy and unique information of the fitted predictions, and $\Syn$ is the joint predictive information that neither of them expresses. Empirically, calibration holds approximately (Appendix~\ref{app:bounds}).

\section{Experiments}

\label{sec:experiments}

\subsection{Experimental Setup}
\label{sec:setup}

\paragraph{Benchmarks.}
We first test the decomposition on a controlled benchmark where the source of the information is known by construction. We then apply it to two benchmarks of mathematical and scientific problems.
In the \textbf{controlled benchmark}, each problem shows a grid of objects and asks for the color or texture of one of them. An object can be drawn in the image, described in the context, or both. Four sets of 100 problems differ only in where the answer can be found: only in the image (\textsc{Img}), only in the context (\textsc{Txt}), in both (\textsc{Red}), or only by combining the two (\textsc{Syn}). Appendix~\ref{app:toy} describes the construction and gives examples.

The two main benchmarks present each problem in four versions that move content from the text to the image. \textbf{MathVerse} \cite{zhang2024mathverse} covers plane geometry, solid geometry, and functions, in the versions Text Dominant, Text Lite, Vision Intensive, and Vision Dominant. \textbf{SciVerse} \cite{guo2025sciverse} covers physics, chemistry, and biology, in the versions Knowledge-rich, Knowledge-lite, Knowledge-free, and Vision-rich. The first three versions of a problem share the same image and differ only in the text. We use the multiple-choice problems that are available in all four versions, with four options each: 663 problems (2,652 samples) from MathVerse \textit{testmini} and 1,068 problems (4,272 samples) from SciVerse (Appendix~\ref{app:data}).

\paragraph{Models.}
We study three MLLMs of similar size: Qwen3.5-4B \cite{qwen35}, LLaVA-OneVision-2.5-4B-Instruct \cite{llavaov25}, and Gemma-3-4B-it \cite{gemma3}. Chains are generated by greedy decoding with up to 1,024 new tokens. Table~\ref{tab:chains} in Appendix~\ref{app:impl} summarizes them. The chains of Qwen and Gemma are long enough to be followed step by step. About half of the chains of LLaVA have at most two steps, so this model is analyzed separately in Appendix~\ref{sec:short}. The controlled benchmark is run with Qwen.

\paragraph{Source pairings.}
We combine the three sources $\Img$, $C$, and $\Hst$ into seven pairings and decompose each of them separately. For example, in \textbf{image vs.\ all text} ($\{\Img\}$, $\{C, \Hst\}$), $\Uni_{\Img}$ is the information that only the image provides and neither the context nor the previous steps do; \textbf{inputs vs.\ history} ($\{\Img, C\}$, $\{\Hst\}$) separates information from the inputs from information in the steps that the model has already written. The main text mainly uses these two pairings and \textbf{image vs.\ context} ($\{\Img\}$, $\{C\}$); the others are given in Appendix~\ref{app:results}. The components are computed separately at each position, so they show how the information is allocated among the sources, not whether information has moved between sources.

\paragraph{Estimation.}
Observations are divided into ten groups of equal width by their relative position in the chain. For the current answer, the observations before any reasoning form an additional group. Each group is estimated from 20 random subsets of 100 observations, and we report the mean and the standard deviation over the subsets. For the next step, each true step competes with three distractors with a cosine similarity of at most 0.98. The last step of each chain is excluded from this target, because it mostly restates the answer in a fixed form. We also report the information $J_\emptyset$ that the \textit{stem-only} condition $\mathcal{S} = \emptyset$ provides, as a baseline for $\Red$ (Appendix~\ref{app:counted}). The two targets have different values and candidate sets, so their components are not compared with each other. Further details are given in Appendix~\ref{app:impl}.

\subsection{Validation of the Decomposition}
\label{sec:toy}
\label{sec:versions}

\begin{table}[t]
\centering
\footnotesize
\setlength{\tabcolsep}{4pt}
\begin{tabular}{lrrrrrrr}
\toprule
 & \multicolumn{3}{c}{Accuracy (\%)} & \multicolumn{4}{c}{PID (bits)} \\
\cmidrule(lr){2-4} \cmidrule(l){5-8}
Set & $\Img$ & $C$ & $\Img,C$ & $\Uni_{\Img}$ & $\Uni_{C}$ & $\Red$ & $\Syn$ \\
\midrule
\textsc{Img} ($\Uni_{\Img}$) & \textbf{98} & 27 & 94 & \textbf{1.02} & 0.00 & 0.00 & 0.10 \\
\textsc{Txt} ($\Uni_{C}$) & 21 & \textbf{97} & 96 & 0.00 & \textbf{1.07} & 0.01 & 0.15 \\
\textsc{Red} ($\Red$) & 99 & 84 & \textbf{100} & 0.47 & 0.00 & \textbf{1.25} & 0.06 \\
\textsc{Syn} ($\Syn$) & 25 & 25 & \textbf{86} & 0.04 & 0.00 & 0.01 & \textbf{0.69} \\
\bottomrule
\end{tabular}
\caption{Current answer on the controlled benchmark, before any reasoning. Accuracy is given for each set of visible sources. The designed component is in parentheses, and the largest component of each row is in bold.}
\label{tab:toy}
\end{table}

We validate the decomposition in two settings in which the source of the information is known: on the controlled benchmark by construction, and in the versions of MathVerse and SciVerse by design.

\paragraph{Controlled benchmark.}
Table~\ref{tab:toy} decomposes image vs.\ context for the current answer before any reasoning. The designed component is the largest on all four sets. The results along the chain and for the next step also follow the construction. On \textsc{Img}, $\Uni_{\Img}$ falls and $\Red$ rises once the chain writes down what the image shows. For the next step, each component is highest in the group of steps where it is expected. These results, and the reason why $\Red$ is still larger than $\Uni_{\Img}$ for image-only steps, are given in Appendix~\ref{app:toy} (Figure~\ref{fig:toy-results}).

\paragraph{Benchmark versions.}
Table~\ref{tab:versions} in Appendix~\ref{app:results} shows that the results of the three models on the two benchmarks agree overall with the division of the datasets into versions: the more image-based a version is, the more unique information the image has, and the less unique information the context has. On MathVerse, for example, $\Uni_{\Img}$ of the current answer is at most 0.03 bits in Text Dominant and 0.21--0.54 in Vision Dominant. The same appendix gives all values for both targets.

In both settings, the main source found by the decomposition agrees overall with the known one. On the controlled benchmark, the decomposition can distinguish which information only one source provides, which several sources share, and which emerges only from their combination. On real problems, the unique components also reflect which modality gives the information.

\subsection{How Does Source Dependence Evolve During Reasoning?}
\label{sec:answer}

\begin{figure*}[t]
\centering
\includegraphics[width=0.9\textwidth,height=0.495\textwidth]{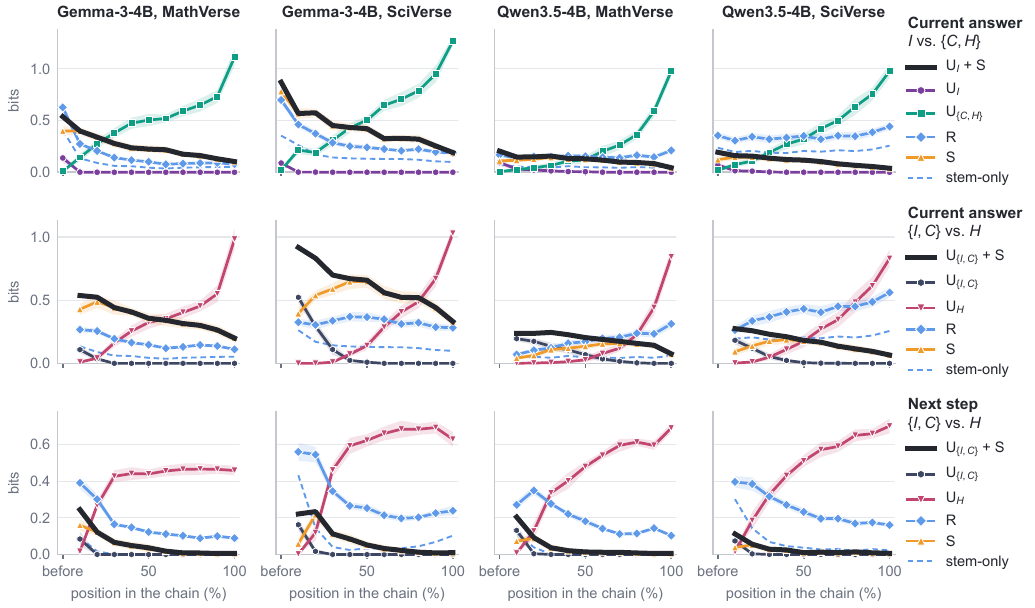}
\caption{Decomposition along the chain. Top: current answer, image vs.\ all text. Middle: current answer, inputs vs.\ history. Bottom: next step, inputs vs.\ history. ``Before'' is the reading before any reasoning; the history is then empty, so only the top row includes it. Bands show $\pm$1 standard deviation over 20 subsets. The thick line is the sum of $\Syn$ and the unique information of the first source, i.e., what the first source adds to the other. The dashed line is the information that the stem-only condition provides, a baseline for $\Red$. The rows have different scales.}
\label{fig:answer}
\end{figure*}

\paragraph{The diminishing contribution of the image becomes predominantly synergistic.}
$\Uni_{\Img} + \Syn$ measures what the image adds when the context and the history are already visible (Figure~\ref{fig:answer}, top). From the reading before any reasoning to the last tenth, it falls from 0.54 and 0.87 bits (MathVerse and SciVerse) to 0.10 and 0.19 in Gemma, and from 0.20 and 0.19 to 0.04 and 0.04 in Qwen. An ablation of the image shows the same decline (Appendix~\ref{app:results}), consistent with Proposition~\ref{prop:kl}, but not what it consists of. The decomposition does: the share of the unique part, $\Uni_{\Img}/(\Uni_{\Img}+\Syn)$, falls from 10--46\% before the reasoning to at most 4\% by the fifth tenth. Almost all of what the image still adds is then $\Syn$, i.e., information that the image alone does not express. Without the fit, the share at this point is 1--17\% in three runs and 65\% in Gemma on SciVerse, but $\Uni_{\Img}$ still vanishes by the last tenth.

\paragraph{The basis of the answer shifts from the inputs to the history.}
What the inputs add to the history, $\Uni_{\{\Img,C\}} + \Syn$ (Figure~\ref{fig:answer}, middle), falls from 0.54 and 0.92 bits in the first tenth to 0.20 and 0.33 in the last in Gemma, and from 0.24 and 0.28 to 0.08 and 0.07 in Qwen. Over the same range, $\Uni_{\Hst}$ rises from at most 0.01 bits to 0.83--1.03 and becomes the largest component in all four runs. In the last tenth, 5--15\% of the readings follow a step that already states the answer, which contributes to the final rise of $\Uni_{\Hst}$, but the shift itself starts much earlier.

\paragraph{The chain of thought does not merely transcribe the inputs.}
In the last tenth, the most probable option is the same as that of the direct answer in only 42\% and 50\% of the readings in Gemma, and in 57\% and 63\% in Qwen. Accordingly, the information that the image and the context provide together without the reasoning falls from 1.17 and 1.59 bits to 0.11 and 0.28 in Gemma; in Qwen, its share of the information in the joint prediction falls to 25\% and 39\% (Table~\ref{tab:agreement}). The chains of LLaVA are too short to be grouped by position, and its separate analysis agrees with this result (Appendix~\ref{sec:short}). The robustness checks are given in Appendix~\ref{sec:robustness}.

\phantomsection
\label{sec:nextstep}
\paragraph{The same shift appears earlier for the next step.}
The inputs provide unique information about the next step only at the beginning of the chain (Figure~\ref{fig:answer}, bottom): $\Uni_{\{\Img,C\}}$ falls from 0.07--0.16 bits in the first tenth to zero from the third on, while $\Uni_{\Hst}$ rises to 0.46--0.70. This is partly due to the target itself: the distractors come from other problems, so a few steps of history are enough to recognize the true step (Appendix~\ref{app:impl}). We therefore use the current answer to judge whether the inputs still matter late in the chain.

Overall, predictive information shifts from the inputs to the generated history, while what the inputs still add to it shrinks.

\subsection{Does the Model Rely on the Image When It Says So?}
\label{sec:imagesteps}

\begin{table}[t]
\centering
\footnotesize
\setlength{\tabcolsep}{4pt}
\begin{tabular}{@{}lrrrrrr@{}}
\toprule
 & \multicolumn{2}{c}{Drop without} & \multicolumn{2}{c}{Next step:} & \multicolumn{2}{c}{Answer:} \\
 & \multicolumn{2}{c}{image (nats)} & \multicolumn{2}{c}{$\Uni_{\Img}$ vs.\ $C$} & \multicolumn{2}{c}{$\Uni_{\Img} + \Syn$} \\
\cmidrule(lr){2-3} \cmidrule(lr){4-5} \cmidrule(l){6-7}
Part of the chain & ref. & other & ref. & other & ref. & other \\
\midrule
\multicolumn{7}{@{}l}{\textit{Gemma, MathVerse}} \\
First third & 0.51 & 0.35 & 0.11 & 0.03 & 0.33 & 0.37 \\
Second third & 0.18 & 0.09 & 0.06 & 0.03 & 0.20 & 0.28 \\
Last third & 0.06 & 0.03 & 0.05 & 0.02 & 0.13 & 0.17 \\
\midrule
\multicolumn{7}{@{}l}{\textit{Gemma, SciVerse}} \\
First third & 0.74 & 0.34 & 0.11 & 0.03 & 0.83 & 0.48 \\
Second third & 0.42 & 0.16 & 0.05 & 0.01 & 0.63 & 0.41 \\
Last third & 0.13 & 0.06 & 0.03 & 0.01 & 0.39 & 0.35 \\
\midrule
\multicolumn{7}{@{}l}{\textit{Qwen, MathVerse}} \\
First third & 0.51 & 0.28 & 0.08 & 0.03 & 0.13 & 0.14 \\
Second third & 0.25 & 0.06 & 0.04 & 0.02 & 0.12 & 0.14 \\
Last third & 0.16 & 0.03 & 0.03 & 0.02 & 0.08 & 0.09 \\
\midrule
\multicolumn{7}{@{}l}{\textit{Qwen, SciVerse}} \\
First third & 0.47 & 0.20 & 0.05 & 0.01 & 0.17 & 0.15 \\
Second third & 0.23 & 0.07 & 0.03 & 0.01 & 0.12 & 0.11 \\
Last third & 0.15 & 0.04 & 0.03 & 0.01 & 0.09 & 0.05 \\
\bottomrule
\end{tabular}
\caption{Steps that refer to the image (ref.) and other steps of the same version and the same tenth of the chain. Drop: decrease of the log-probability per token of the step when the image is removed and the context and the history stay visible. Next step: $\Uni_{\Img}$ for image vs.\ context, in bits. Answer: $\Uni_{\Img} + \Syn$ for image vs.\ all text on the current answer before the step is written, in bits, without the first step of a chain. The 95\% bootstrap intervals of the drops over chains are within $\pm$0.05.}
\label{tab:imagesteps}
\end{table}

A step that names the image is often read as evidence that the model uses the image. We therefore form a group of the steps that contain one of the words \textit{image}, \textit{figure}, \textit{diagram}, \textit{picture}, \textit{illustration}, or \textit{drawing}, and compare it with the same number of other steps from the same benchmark version and the same tenth of the chain. The steps that refer to the image make up 9--17\% of the steps in the first third of the chain and 2--7\% in the last.

These steps depend on the image more than the other steps, in every third and in all four runs (Table~\ref{tab:imagesteps}). When the image is removed, the log-probability of their tokens falls by 0.47--0.74 nats in the first third, compared with 0.20--0.35 for the other steps. The decomposition agrees: compared with the context, the image provides more unique information about these steps than about the others, 0.05--0.11 vs.\ 0.01--0.03 bits in the first third, and this holds in all twelve comparisons. For these steps, $\Uni_{\Img}$ also exceeds $\Uni_{C}$ everywhere. The dependence declines along the chain, however. In the last third, $\Uni_{\Img}$ is 0.03--0.05 bits, and removing the image lowers the log-probability by only 0.06--0.16 nats, less than for the other steps in the first third, and the image adds at most 0.05 bits to the answer before 48--68\% of these steps, compared with 12--42\% in the first third (Appendix~\ref{app:gradcam}).

\begin{figure*}[t]
\centering
\includegraphics[width=0.9\textwidth,height=0.414\textwidth]{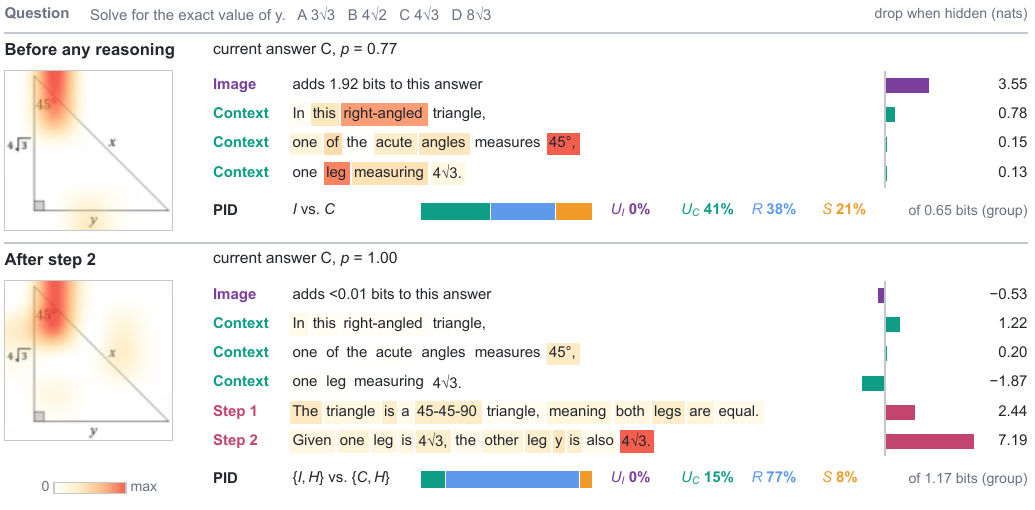}
\caption{Attribution and decomposition for the same problem before the reasoning and after the second step. Colors: effect of image regions (Grad-CAM) and words (word-by-word occlusion) on the current answer. Bars: drop in the log-odds of the current answer when the whole image, a whole sentence, or a whole step is hidden. PID: shares of the four components in the joint information, averaged over the group of this position. See Appendix~\ref{app:gradcam}.}
\label{fig:gradcam}
\end{figure*}

For the current answer, the reference makes little difference: what the image adds before such a step is close to what it adds before the other steps.
Thus, late visual references need not indicate continued reliance on the original image.

\subsection{Does the Answer Rely on the Same Source as the Step?}
\label{sec:joint}

At each step, we compare the main source of the step with that of the answer before it is written. The two mostly agree, but not always: in Gemma and Qwen, among the steps where both have a clear main source, 22--28\% have opposite ones, one mainly the image and the other mainly the context, compared with 37--47\% when the answers are shuffled. Such steps are 4--7\% of all steps (Appendix~\ref{app:joint}).

\textbf{The disagreement goes both ways.} A step can describe the image while the answer depends on the context: removing the image makes the step less likely but leaves the answer unchanged, whereas removing the context changes it (Figure~\ref{fig:case-context}). Such a description can also miss the evidence that decides the answer. Conversely, a step can restate a condition from the context while the value needed to apply it still has to be read from the image (Figure~\ref{fig:case-image}).

\textbf{A source can hand over its role to the chain of thought.} In these examples, once the key reading or clue is written into a step, removing its original source no longer changes the answer, whether the content is correct or misleading. This agrees with the shift to the history in Section~\ref{sec:answer}. Thus, the source supporting a reasoning step need not be the source supporting the answer.

\subsection{Locating Information in Image Regions and Text Spans}
\label{sec:gradcam}

Grad-CAM \cite{selvaraju2017grad} can show which image regions influenced the answer, but not whether the image still brings information at this point. We combine attribution and decomposition at the same position in the chain: attribution finds the image regions and text spans that influence the current answer, and the decomposition gives the shares of the joint information that the sources they belong to contribute as unique, redundant, and synergistic information. Before the reasoning, we use $\Img$ vs.\ $C$; after a step has been written, we use $\{\Img,\Hst\}$ vs.\ $\{C,\Hst\}$.

Figure~\ref{fig:gradcam} gives an example. Before the reasoning, the answer to this problem depends mainly on the image.
The hottest part of both the image and the text is the condition 45$^\circ$. Before reasoning, both visual and textual attribution highlight the \(45^\circ\) angle, and the image contributes 1.92 bits to the prediction for this instance. At the corresponding group level, redundancy accounts for 38\% of the joint information and synergy for another 21\%, while image-unique information is negligible.

After the second step is written, the answer depends mainly on the chain of thought. The hot spot in the image is still the 45$^\circ$ angle, but the information that the image adds beyond the other sources for this problem falls from 1.92 bits to less than 0.01 bits. Hiding the second step causes the largest drop (7.19 nats), and the hottest word in it is exactly its conclusion ``$4\sqrt{3}$''. The shares of the group change accordingly: $\Syn$ falls from 21\% to 8\%, and $\Red$ rises from 38\% to 77\%, which includes the information that the history provides. Appendix~\ref{app:gradcam} gives three more examples and tests the heat maps.

\section{Conclusion}
We applied PID along multimodal CoT to characterize how images, textual context, and reasoning history contribute to next-step discriminability and current-answer predictions. Our results reveal a gradual shift in predictive information from the original inputs to the generated history, while what the image adds to the text steadily declines and becomes almost entirely synergistic. We further show that the sources supporting reasoning steps need not coincide with those supporting the answer, and that PID complements attribution by characterizing the information provided by attributed sources. Our framework characterizes agreement-oriented predictive information across groups of reasoning steps, rather than tracing information transfer or establishing causal faithfulness from individual reasoning traces.

\section*{Limitations}

\paragraph{Scope of the measure.}
Our framework quantifies how much information each source provides in agreement with the model's joint prediction, and how this information is divided into unique, redundant, and synergistic components. It works at the level of sources and does not locate the image regions or text tokens that the information comes from. This is the task of attribution methods such as Grad-CAM \cite{selvaraju2017grad}, which our framework complements rather than replaces: attribution shows where the influence lies, and the decomposition shows what kind of information the source contributes (Appendix~\ref{app:gradcam}).

\paragraph{Groups of observations.}
Information is defined over a distribution, so the components describe groups of observations and not single problems or steps. The size of a group is also limited: the convex program grows quadratically with the number of observations, so we estimate each group from 20 random subsets of 100 observations and report the mean and the standard deviation. For the next step, each observation covers four candidates, since PID requires a fixed set of outcomes while reasoning steps are open-ended.

\paragraph{Removal of sources.}
We limit the removal of sources to Gaussian noise for the image and to deletion or attention masking for the text, since these are the conventional choices in the field \cite{xiu2026a, yang2026}.
\section*{Ethical Considerations}

This work does not involve human subjects, user studies, or the collection of personal data. All experiments are conducted offline with openly released models on two public benchmarks, MathVerse and SciVerse, and on a controlled benchmark of synthetic images that we construct.

Chains of thought are increasingly presented to users as explanations of model behavior, and a fluent step such as ``From the image'' can invite unwarranted trust. Our framework supports more transparent use of multimodal models: it measures which sources the predictions draw on at each stage of the reasoning, instead of relying on what the text claims. This can help developers and auditors notice when a model that appears visually grounded relies mainly on its own previous text.

The framework analyzes existing models without modifying them and introduces no new generation capability. As with other interpretability methods, its results are most informative when combined with task-specific evaluation, especially in high-stakes domains.

\makeatletter
{\let\@noitemerr\relax\bibliography{references}}
\makeatother

\newpage
\appendix

\section{Experimental and Methodological Details}

\subsection{Data Processing}
\label{app:data}

We exclude the image-only version of each benchmark, since its text contains no context to remove.
A problem enters the analysis only if all four versions are usable, so the versions are paired.
In MathVerse, 30 problems with five options and 7 with six options are reduced to four options that include the correct one; in SciVerse, 7 problems with three options receive a hand-written fourth option.
The problems are split 1:1 by problem, stratified by subject, and all versions of a problem fall in the same half.
The first half is used only to estimate the image noise statistics; all samples enter the decomposition.
In SciVerse, the Knowledge-free and Vision-rich versions of 699 problems have the same text and image; we keep them, since each version is analyzed as the benchmark defines it.

\subsection{Implementation Details}
\label{app:impl}

\paragraph{Generation.}
Both benchmarks use the MathVerse CoT instruction, with the image preceding the text. We disable dedicated thinking modes so that reasoning appears in the visible response. Generation stops at the end-of-sequence token or after 1,024 new tokens.

The token limit is reached by 14\% and 20\% of the chains of Qwen, 33\% and 11\% of those of Gemma, and at most 1.5\% of those of LLaVA. The chains state the correct answer for 58\% (MathVerse) and 57\% (SciVerse) of the samples with Qwen, 60\% and 48\% with LLaVA, and 43\% and 37\% with Gemma. All models run in bfloat16, with the output layer in float32, at fixed Hugging Face revisions. The prompts are given in \textit{Prompt}~\ref{app:prompts}.

\paragraph{Sentence splitting.}
We split the chain on the generated token ids at a period followed by whitespace, at the end of the text, and at blank lines.
Periods in numbers, common abbreviations, option labels and list numbering do not split.
A piece ending in a colon, or a horizontal rule, is joined to the next piece, and a display formula is joined to the previous one.
A piece shorter than 20 tokens is merged into the next one, except for the last piece, so that a short answer line stays a step of its own.
When a chain reaches the token limit, its incomplete last sentence is dropped.
Table~\ref{tab:chains} gives the resulting number of steps.

\begin{table}[t]
\centering
\small
\setlength{\tabcolsep}{4pt}
\begin{tabular}{llrr}
\toprule
Model & Domain & \#Steps & Avg.\ steps \\
\midrule
\multirow{4}{*}{Qwen3.5-4B} & Math & 33,312 & 12.6 \\
 & Physics & 24,440 & 15.7 \\
 & Chemistry & 21,090 & 14.9 \\
 & Biology & 17,602 & 13.5 \\
\midrule
\multirow{4}{*}{LLaVA-OV-2.5-4B} & Math & 7,555 & 2.8 \\
 & Physics & 5,728 & 3.7 \\
 & Chemistry & 5,169 & 3.7 \\
 & Biology & 3,691 & 2.8 \\
\midrule
\multirow{4}{*}{Gemma-3-4B} & Math & 42,742 & 16.1 \\
 & Physics & 22,932 & 14.8 \\
 & Chemistry & 17,935 & 12.7 \\
 & Biology & 13,318 & 10.2 \\
\bottomrule
\end{tabular}
\caption{Statistics of the chains of thought generated by each model. \#Steps: total number of steps over all chains. Avg.\ steps: mean number of steps per chain.}
\label{tab:chains}
\end{table}

\paragraph{Scoring.}
Both targets use a single paraphrase of the generation instruction (\textit{Prompt}~\ref{app:prompts}) to avoid dependence on its exact wording while keeping the cost of the eight conditions tractable. Predictions are read at temperature 1; only the single-source predictions are subsequently transformed by Eq.~\ref{eq:fitted}. With all sources visible, the generated step ranks first among the four candidates in 94--100\% of the observations in every position group of every run. With history alone, this share rises from 65--82\% in the first tenth of the chains of Qwen and Gemma to at least 99\% in the last.

\paragraph{Modality removal.}
\label{app:removal}
We replace image features with Gaussian noise of matching per-dimension mean and standard deviation to preserve the number and scale of image tokens. The noise is drawn once per sample and reused across conditions and positions. We delete the context because the remaining question is coherent, and mask the history (zeroing its attention mask and input embeddings) to preserve the positions of the subsequent cue or candidate. The stem, options, and other visible sources are retained in each case.

The fitted temperature and biases (Eq.~\ref{eq:fitted}) adjust systematic changes in confidence and class preference. Removal procedures are fixed across positions, versions, and models; the resulting components remain conditional on these procedures.

\paragraph{Current answer.}
The answer stated in a chain is extracted by rule and compared with the correct letter.
When the current-answer target is read, the cue ``Therefore, the correct option is'' is preceded by a blank line when the history is not empty.
The probability of an option letter sums the token variants ``A'', `` A'' and ``(A'', and at each decoding step we consider the five most probable tokens.

We accumulate the option probabilities over the decoding steps:
\begin{equation}
  \label{eq:answer}
  \begin{aligned}
    P(y) &= \sum_{t=1}^{T} w_t \, P_t(y), \\
    w_1 &= 1, \qquad w_{t+1} = w_t \, P_t(g_t),
  \end{aligned}
\end{equation}
where $P_t(y)$ sums the token variants of letter $y$ and $g_t$ is the most probable non-letter token at step $t$. The rollout of Eq.~\ref{eq:answer} uses at most $T=5$ steps and stops once $w_t<0.01$. Following \citet{yang2026}, we renormalize $P$ over the answer options to obtain $P_{\mathcal{S}}(\Yans_k)$.

\paragraph{Next step.}
The distractors of a step are the three sentences from other problems of the same version that are most similar to it, with a cosine similarity of at most 0.98 and no two with the same text. The last step of each chain is excluded.

Each candidate $c$ is scored by its mean token log-probability under teacher forcing,
\begin{equation}
  \label{eq:step}
  \ell_{\mathcal{S}}(c) = \frac{1}{|c|} \sum_{t=1}^{|c|} \ln P_{\mathcal{S}}(c_t \mid c_{<t}),
\end{equation}
and $P_{\mathcal{S}}(\Ystep_k)$ is the softmax of $\ell_{\mathcal{S}}$ over the candidates. The mean is used because the total log-probability favors short candidates.

\paragraph{Decomposition.}
As in prior work \citep{xiu2026a}, each single-source prediction is read with the other source withheld. The conditions for consistency with a joint distribution and the interpretation of the resulting synergy are given in Appendix~\ref{app:bounds}. We implement the convex program in CVXPY following \citet{liang2023quantifying}, using Clarabel with SCS as a fallback for numerical failures. Unlike in their work, the distributions are constructed from model predictions and not from discretized modality features. Its size grows quadratically with $N$, so we average the components over random subsets of observations. All reported solves completed, and $\Syn$ is never below $-0.01$ bits.

\paragraph{Prompts}
\label{app:prompts}

All prompts are wrapped in the chat template of each model, with the image placed before the text of the user turn.
\texttt{\{question\}} is the question of the sample followed by its options, in the form ``\texttt{Choices:\textbackslash nA:\ldots\textbackslash nB:\ldots\textbackslash nC: ...}''.

\subparagraph{Generation.}
The chain is generated under the CoT instruction of MathVerse, which we use for both benchmarks:
\begin{quote}\small\ttfamily
Please first conduct reasoning, and then answer the question and provide the correct option letter, e.g., A, B, C, D, at the end.\\
Question: \{question\}
\end{quote}

\subparagraph{Scoring.}
Both targets are read under a paraphrase of the generation instruction:
\begin{quote}\small\ttfamily
Reason through the problem step by step, then give the letter of the correct option at the end.\\
Question: \{question\}
\end{quote}
When the context is removed, \texttt{\{question\}} is replaced by the stem of the problem followed by the same options.
In MathVerse, the stem is the text shared by the four versions; in SciVerse, it is the core question extracted from the problem.
The history $\Hst_k$ follows in the assistant turn.

\subparagraph{Current-answer cue.}
After the history, the current-answer target appends
\begin{quote}\small\ttfamily
Therefore, the correct option is
\end{quote}

\subsection{Choice of Next-Step Distractors}
\label{app:hardneg}

The next-step target measures recognition of the generated step, not its correctness. Same-question hard negatives that change only a calculation result or intermediate conclusion would hold entities, values, and wording fixed, removing part of the predictive information that we aim to decompose. They may also conflate recognition with correctness when the generated step is wrong. Such candidates would therefore define a different target.

We instead select similar, naturally generated steps from other problems of the same benchmark version, without prescribing which information distinguishes them. Distractors need not be logically incorrect, but must differ from the generated step. Steps from other versions of the same problem frequently overlap: in Gemma and Qwen, 17.6--30.7\% have identical counterparts and 24.5--35.1\% have identical or nearly identical counterparts (word-set overlap of at least 0.8), compared with at most 0.1\% for either measure in chains of randomly selected other problems.

This design makes recognition easier as history accumulates: history-only recognition rises from 65--82\% in the first tenth to at least 99\% in the last (Appendix~\ref{app:impl}). History dominance thus indicates next-step discriminability, not the absence of input dependence. We examine the latter using candidate-independent drops in mean token log-probability under source removal (Table~\ref{tab:numbers}) and current-answer predictions.

\subsection{Marginals of the Fitted Predictions}
\label{sec:method-marginals}

We detail the construction in Section~\ref{sec:method-pid}, writing $P_{12}$ and $P_i$ as $P_{\mathcal{S}_{12}}$ and $P_{\mathcal{S}_i}$ where the visible sources have to be explicit.

\paragraph{Observations and groups.}
$P_{\mathcal{S}}(y\mid a)$ is the prediction of Section~\ref{sec:method-read} for observation $a=(j,k)$ of Section~\ref{sec:method-pid}, with the history $\Hst_k$ of chain $j$ and the target $\Ystep_k$ or $\Yans_k$. We group observations into ten equal-width intervals of relative position: $k$ divided by chain length for the next step, and history length divided by the largest history length read in that chain for the current answer. Empty histories form a separate current-answer group. We pool observations across all four benchmark versions or restrict them to a single version, depending on the analysis. Groups may also be defined by step type.

\paragraph{Joint distribution.}
For a group of $N$ observations, let $\mathcal{S}_1$ and $\mathcal{S}_2$ be the visible source sets, with $\mathcal{S}_{12}=\mathcal{S}_1\cup\mathcal{S}_2$. The index $a$ represents the input visible to source $X_i$, including the shared stem, options, and (for the next step) candidate sentences. Every observation has the same weight:
\begin{equation*}
  P(A=a,Y=y)=\tfrac{1}{N}\,P_{\mathcal{S}_{12}}(y\mid a).
\end{equation*}
Both sources take their values from the same observation, so $(X_1,X_2)$ identifies $A$, and
\begin{equation*}
  \MI(X_1,X_2;Y)=\MI(A;Y)=J_{12}.
\end{equation*}

\paragraph{Fitted predictions.}
For each source and group, the map of Eq.~\ref{eq:fitted} has five parameters for the four-outcome targets: one temperature, which adjusts the confidence, and four biases, which adjust the class preference. We use five-fold cross-fitting, assigning all observations of a chain to the same fold. The fit changes neither the joint prediction nor $J_{12}$.

\paragraph{Log-odds ordering.}
Written with its normalizer $Z_i(a)$, Eq.~\ref{eq:fitted} is
\begin{equation}
  \label{eq:log-fitted}
  \ln q_i(y\mid a)=\tfrac{1}{\tau_i}\ln P_{\mathcal{S}_i}(y\mid a)+b_{i,y}-\ln Z_i(a).
\end{equation}
Subtracting this for two target values $y$ and $y'$ cancels $Z_i(a)$:
\begin{equation}
  \label{eq:logodds}
  \begin{aligned}
    \ln \frac{q_i(y \mid a)}{q_i(y' \mid a)} ={}& \frac{1}{\tau_i} \ln \frac{P_{\mathcal{S}_i}(y \mid a)}{P_{\mathcal{S}_i}(y' \mid a)} \\
    & + b_{i,y} - b_{i,y'}.
  \end{aligned}
\end{equation}
Subtracting this for two observations $a$ and $a'$ with the same parameters cancels the biases:
\begin{equation*}
  \begin{aligned}
    &\ln \frac{q_i(y \mid a)}{q_i(y' \mid a)}-\ln \frac{q_i(y \mid a')}{q_i(y' \mid a')} \\
    &\;=\frac{1}{\tau_i}\left[\ln \frac{P_{\mathcal{S}_i}(y \mid a)}{P_{\mathcal{S}_i}(y' \mid a)}-\ln \frac{P_{\mathcal{S}_i}(y \mid a')}{P_{\mathcal{S}_i}(y' \mid a')}\right].
  \end{aligned}
\end{equation*}
Since $\tau_i>0$, the difference keeps the sign of the bracket: the map preserves the order of the evidence across observations. The biases can still change the most probable value within an observation.

\paragraph{Source--target marginals.}
Summing Eq.~\ref{eq:marginals} over the observations gives the same target marginal for both sources,
\begin{equation*}
  \sum_a\widetilde{P}_i(a,y)=\bar{P}(y)\,\frac{\sum_a q_i(y\mid a)}{\sum_{a'}q_i(y\mid a')}=\bar{P}(y).
\end{equation*}
Hence $\Delta$ in Eq.~\ref{eq:broja} is nonempty, since it contains
\begin{equation*}
  Q(a,b,y)=\frac{\widetilde{P}_1(a,y)\,\widetilde{P}_2(b,y)}{\bar{P}(y)}.
\end{equation*}
Two special cases show what $J_i$ measures:
\begin{align*}
  q_i(y\mid a)=q_i(y) &\;\Rightarrow\; \widetilde{P}_i(a,y)=\tfrac{1}{N}\bar{P}(y) \\
  &\;\Rightarrow\; J_i=0, \\
  q_i=P_{\mathcal{S}_{12}} &\;\Rightarrow\; \widetilde{P}_i(a,y)=\tfrac{1}{N}P_{\mathcal{S}_{12}}(y\mid a) \\
  &\;\Rightarrow\; J_i=J_{12}.
\end{align*}

\paragraph{Subsets.}
Cross-fitting is performed once on the full group before drawing the random subsets of 100 observations (Section~\ref{sec:setup}). Eqs.~\ref{eq:joint} and~\ref{eq:marginals} are computed separately on each subset, so $N$, $\bar{P}(y)$, and the sum over $a'$ refer to that subset.

\subsection{Controlled Benchmark}
\label{app:toy}

\paragraph{Construction.}
Each board has $2 \times 3$ or $3 \times 3$ cells. Its objects have distinct shapes (circle, triangle, square, star, cross, hexagon, heart), and each has one of five colors (red, green, blue, black, purple) and one of five textures (solid, horizontal stripes, vertical stripes, dots, grid). A visible object is drawn in its cell. A hidden object is not drawn, so its cell looks empty, and only the text describes it. The four sets are built as follows.
\begin{itemize}
  \setlength{\itemsep}{0pt}
  \item \textsc{Img}: the target is visible, and the text describes only other objects.
  \item \textsc{Txt}: the target is hidden, and the text states the requested attribute.
  \item \textsc{Red}: no object is hidden, and the text gives the position, color, and texture of every object.
  \item \textsc{Syn}: the text identifies the target or relates it to another object, and the image shows the requested attribute.
\end{itemize}

\begin{figure*}[t]
\centering
\small
\setlength{\tabcolsep}{5pt}
\begin{tabular}{@{}p{0.23\textwidth}p{0.23\textwidth}p{0.23\textwidth}p{0.23\textwidth}@{}}
\multicolumn{1}{c}{\textsc{Img}} & \multicolumn{1}{c}{\textsc{Txt}} & \multicolumn{1}{c}{\textsc{Red}} & \multicolumn{1}{c}{\textsc{Syn}} \\[2pt]
\centering\includegraphics[width=0.17\textwidth]{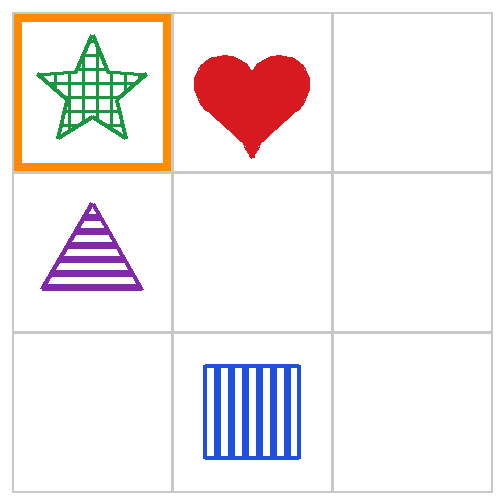} &
\centering\includegraphics[width=0.17\textwidth]{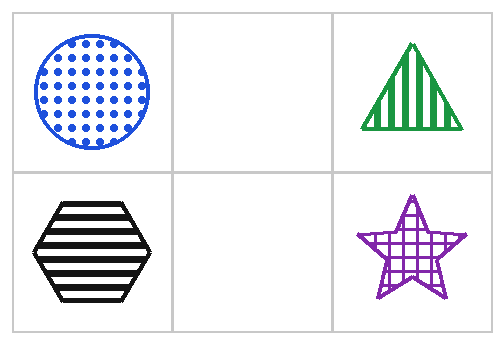} &
\centering\includegraphics[width=0.17\textwidth]{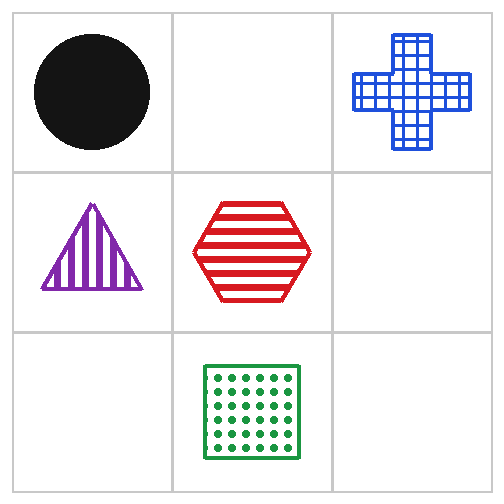} &
\centering\includegraphics[width=0.17\textwidth]{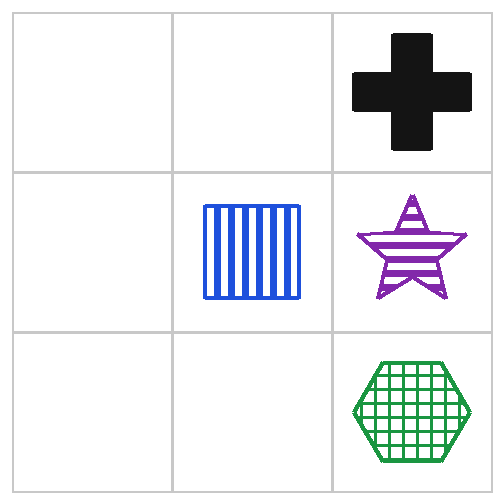} \tabularnewline[2pt]
\raggedright\textbf{Text:} [\ldots] The board also has a circle with a grid pattern; its color is black. There is a purple cross with a grid pattern on the board. &
\raggedright\textbf{Text:} [\ldots] There is a green triangle in the top-right cell. There is a heart in the bottom-middle cell; it is blue and it has a grid pattern. &
\raggedright\textbf{Text:} [\ldots] The center cell contains a hexagon; its color is red and it has horizontal stripes. There is a blue cross in the top-right cell; it is grid-patterned. &
\raggedright\textbf{Text:} [\ldots] The bottom-left cell contains a heart. It has vertical stripes. The heart shares its color with the star. \tabularnewline[2pt]
\raggedright\textbf{Question:} Which texture does the object in the orange frame have? &
\raggedright\textbf{Question:} What is the pattern of the heart? &
\raggedright\textbf{Question:} What is the texture of the cross? &
\raggedright\textbf{Question:} What is the color of the heart? \tabularnewline[2pt]
\raggedright\textbf{Options:} A: horizontal stripes, \underline{B: grid}, C: dots, D: vertical stripes &
\raggedright\textbf{Options:} A: horizontal stripes, B: solid, \underline{C: grid}, D: dots &
\raggedright\textbf{Options:} A: horizontal stripes, B: solid, C: vertical stripes, \underline{D: grid} &
\raggedright\textbf{Options:} \underline{A: purple}, B: black, C: green, D: blue \tabularnewline
\end{tabular}
\caption{One example from each set of the controlled benchmark. The correct option is underlined, and [\ldots] marks omitted sentences of the text.}
\label{fig:toy}
\end{figure*}

\paragraph{Format.}
As in the main benchmarks, a sample consists of an image, a text, a question, and four options, of which one is correct (Figure~\ref{fig:toy}). The text is the part that is removed with the context; the question and the options always stay. Descriptions are filled into varied templates. Half of the questions ask for a color and half for a texture, and the correct option is balanced over the four letters. The target is given by its shape, by its position, or by a marker, which is an orange frame in the image or a statement in the text. Shape and position are never asked for, because the visible layout could reveal them.

\paragraph{Chains.}
Qwen3.5-4B answers 89\%, 100\%, 100\%, and 86\% of the problems correctly on \textsc{Img}, \textsc{Txt}, \textsc{Red}, and \textsc{Syn}, with 895, 530, 396, and 907 steps. Generation, step splitting, and scoring follow the main experiments, and distractors are drawn from the same set. The groups before any reasoning use all 100 problems of a set at once; all other groups are means over 20 random subsets of 100 observations.

\begin{figure*}[t]
\centering
\includegraphics[width=\textwidth]{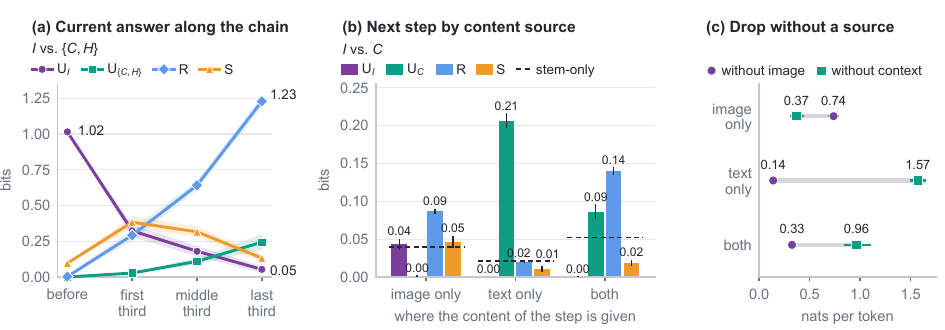}
\caption{Results along the chain on the controlled benchmark. (a) \textsc{Img}, before any reasoning and in each third of the chain, for image vs.\ all text; in this panel, the text includes the previous steps. (b, c) Steps of all four sets, grouped by whether their content is given in the image only, in the text only, or in both. (b) decomposes image vs.\ context. Dashed lines mark the information that the stem-only condition provides, the starting line for $\Red$. (c) shows the drop in the mean token log-probability of the true step without the image or without the context, while the history stays visible; lines through the markers are 95\% bootstrap intervals over problems. Bands in (a) and lines in (b) show $\pm$1 standard deviation over 20 subsets.}
\label{fig:toy-results}
\end{figure*}

\paragraph{Current answer along the chain.}
The components also change along the chain as the construction predicts. On \textsc{Img}, the context does not contain the answer, so the text can provide it only through what the model writes in the chain. Accordingly, $\Uni_{\Img}$ falls from 1.02 to 0.05 bits, and $\Red$ rises from 0.00 to 1.23 (Figure~\ref{fig:toy-results}a).

\paragraph{Step-level results.}
Figure~\ref{fig:toy-results}b and Table~\ref{tab:toy-history} group steps by the source of their content. With and without history, $\Uni_1$ is highest for image-only steps and $\Uni_2$ for text-only steps. Source removal confirms this ordering (Figure~\ref{fig:toy-results}c). Without history, $\Red$ is highest for steps given in both sources, but it exceeds $\Uni_1$ even for image-only steps: about half of their redundancy is accounted for by the stem-only baseline, and much of the remainder reflects shared phrasing (Table~\ref{tab:toy-tokens}). With history included in both sources, $\Red$ is highest for image-only steps (0.50 bits), for which history alone already provides 0.44 bits. Their unique components are then close (0.05 vs.\ 0.03 bits), making the separation less clear than without history.

\begin{table}[t]
\centering
\footnotesize
\setlength{\tabcolsep}{3pt}
\begin{tabular}{@{}lrrrrrr@{}}
\toprule
 & \multicolumn{4}{c}{PID (bits)} & \multicolumn{2}{c}{Drop (nats/token)} \\
\cmidrule(lr){2-5} \cmidrule(l){6-7}
Content in & $\Uni_1$ & $\Uni_2$ & $\Red$ & $\Syn$ & $-$img & $-$text \\
\midrule
\multicolumn{7}{@{}l}{\textit{Without history: $\{\Img\}$ vs.\ $\{C\}$}} \\
Image only & 0.043 & 0.001 & \textbf{0.087} & 0.047 & 0.69 & 0.47 \\
Text only & 0.000 & \textbf{0.207} & 0.020 & 0.010 & 0.13 & 1.62 \\
Both & 0.001 & 0.086 & \textbf{0.140} & 0.019 & 0.31 & 0.93 \\
\midrule
\multicolumn{7}{@{}l}{\textit{With history: $\{\Img,\Hst\}$ vs.\ $\{C,\Hst\}$}} \\
Image only & 0.053 & 0.026 & \textbf{0.502} & 0.031 & 0.74 & 0.37 \\
Text only & 0.001 & \textbf{0.305} & 0.266 & 0.009 & 0.14 & 1.57 \\
Both & 0.006 & 0.122 & \textbf{0.322} & 0.011 & 0.33 & 0.96 \\
\bottomrule
\end{tabular}
\caption{Step-level results for the next step on the controlled benchmark. The largest component of each row is in bold. Drop: decrease of the mean token log-probability of the true step when one source is removed. All 95\% bootstrap intervals over problems are within $\pm$0.14 of the reported drops.}
\label{tab:toy-history}
\end{table}

\paragraph{Token-level analysis.}
To distinguish content-bearing words from shared phrasing, we assign tokens to five types using a fixed word list: color and texture, shape, position, number (digits, number words, and names of points and variables), and other. The list uses neither step labels nor problem facts and covers 94\% of the color and texture tokens on which the step labels rely. We decompose each token type separately, treating a token as one observation and keeping its preceding step tokens visible.

Let $p_{\mathcal{S}}$ be the probability of the generated token under visible sources $\mathcal{S}$, and $p_0$ its probability under the shared condition $\mathcal{S}_1\cap\mathcal{S}_2$ (neither source without history, or history alone with it). The two target outcomes are the generated token and any other token, in random order. Following the normalization used in multiple-choice scoring \citep{holtzman2021surface}, we divide each outcome probability by its shared-condition probability and renormalize:

\begin{equation}
  \label{eq:token-score}
  q_{\mathcal{S}} = \frac{p_{\mathcal{S}} / p_0}{p_{\mathcal{S}} / p_0 + (1 - p_{\mathcal{S}}) / (1 - p_0)}.
\end{equation}
An unchanged token probability gives $q_{\mathcal{S}}=0.5$. This correction removes the preference for tokens that are probable regardless of the sources. We then fit the marginals as in Eq.~\ref{eq:fitted}, separately for each step group and token type.

For color and texture, shape, and position tokens, the expected component is largest in all three groups, with and without history (Table~\ref{tab:toy-tokens}). For example, on image-only color and texture tokens without history, $\Uni_1=0.61$ and $\Red=0.07$ bits. For the other tokens of image-only steps, $\Uni_1$ is at most 0.07 bits, compared with $\Red=0.17$--$0.18$ and $\Syn=0.28$--$0.33$ bits. Outside image-only steps, $\Uni_1$ is at most 0.04 bits for every type. We omit number-token results because text-only and shared-content steps contain only 90 and 45 such tokens, respectively.

Without fitting, the largest component for color and texture tokens and for shape tokens is unchanged. With fitting but without Eq.~\ref{eq:token-score}, a probability increase from 0.2 to 0.4 still favors the other outcome, and the expected component is not always largest: $\Uni_2$ exceeds $\Red$ for shared color and texture tokens, and $\Syn$ dominates for image-only shape tokens. Across all variants and token types, $\Uni_1$ remains highest for image-only steps and $\Uni_2$ for text-only steps, with and without history.

\paragraph{Why the main experiments use the step level.}
Tables~\ref{tab:toy-history} and~\ref{tab:toy-tokens} agree on cross-group comparisons of unique information and, for content-bearing tokens, on the ordering of the two unique components within a group. Redundancy is less stable: without history, it is highest for shared-content steps at the step level and for content-bearing tokens, but not for phrasing tokens. Within image-only steps, $\Red$ exceeds $\Uni_1$ at the step level, while the reverse holds for content-bearing tokens. Shared phrasing and, when included, shared history contribute to step-level redundancy.

We therefore compare components across positions and versions, compare the two unique components within a group, and read $\Red$ relative to the stem-only baseline, rather than ranking redundancy against uniqueness to infer the semantic origin of a step. The token-level validation requires identifiable content words with known sources. MathVerse and SciVerse do not provide such labels: the controlled-benchmark word list finds color or texture words in only 2--4\% of their steps, and numbers may be read from either input or computed during reasoning. We instead examine number-token dependence through direct ablations (Appendix~\ref{app:results}) and use the current answer to assess input contributions late in the chain (Section~\ref{sec:nextstep}).

\begin{table}[t]
\centering
\footnotesize
\setlength{\tabcolsep}{2.6pt}
\begin{tabular}{@{}lrrrrrrrr@{}}
\toprule
 & \multicolumn{4}{c}{Without history} & \multicolumn{4}{c}{With history} \\
\cmidrule(lr){2-5} \cmidrule(l){6-9}
Content in & $\Uni_1$ & $\Uni_2$ & $\Red$ & $\Syn$ & $\Uni_1$ & $\Uni_2$ & $\Red$ & $\Syn$ \\
\midrule
\multicolumn{9}{@{}l}{\textit{Color and texture} (886 / 638 / 435 tokens)} \\
Image only & \textbf{0.61} & 0.00 & 0.07 & 0.08 & \textbf{0.69} & 0.00 & 0.01 & 0.08 \\
Text only & 0.00 & \textbf{0.82} & 0.08 & 0.03 & 0.00 & \textbf{0.87} & 0.05 & 0.03 \\
Both & 0.00 & 0.16 & \textbf{0.59} & 0.11 & 0.00 & 0.16 & \textbf{0.58} & 0.11 \\
\midrule
\multicolumn{9}{@{}l}{\textit{Shape} (491 / 429 / 260 tokens)} \\
Image only & \textbf{0.45} & 0.00 & 0.17 & 0.20 & \textbf{0.49} & 0.00 & 0.14 & 0.20 \\
Text only & 0.00 & \textbf{0.82} & 0.00 & 0.07 & 0.00 & \textbf{0.85} & 0.00 & 0.06 \\
Both & 0.00 & 0.23 & \textbf{0.56} & 0.11 & 0.00 & 0.25 & \textbf{0.53} & 0.11 \\
\midrule
\multicolumn{9}{@{}l}{\textit{Position} (718 / 579 / 405 tokens)} \\
Image only & \textbf{0.25} & 0.00 & 0.17 & 0.20 & \textbf{0.40} & 0.00 & 0.11 & 0.19 \\
Text only & 0.00 & \textbf{0.61} & 0.08 & 0.10 & 0.00 & \textbf{0.77} & 0.02 & 0.08 \\
Both & 0.04 & 0.02 & \textbf{0.46} & 0.29 & 0.02 & 0.03 & \textbf{0.44} & 0.33 \\
\midrule
\multicolumn{9}{@{}l}{\textit{Other} (6{,}269 / 6{,}880 / 3{,}751 tokens)} \\
Image only & 0.01 & 0.03 & 0.17 & \textbf{0.28} & 0.07 & 0.00 & 0.18 & \textbf{0.33} \\
Text only & 0.00 & \textbf{0.47} & 0.03 & 0.11 & 0.00 & \textbf{0.55} & 0.02 & 0.12 \\
Both & 0.00 & 0.16 & 0.11 & \textbf{0.33} & 0.00 & 0.18 & 0.11 & \textbf{0.36} \\
\bottomrule
\end{tabular}
\caption{Token-level analysis of the next step on the controlled benchmark, in bits. Without history, the sources are $\{\Img\}$ and $\{C\}$; with history, they are $\{\Img,\Hst\}$ and $\{C,\Hst\}$. Parentheses give the number of tokens in image-only steps, text-only steps, and steps given in both sources. Values are means over 20 random subsets of 100 tokens, with standard deviations of at most 0.05. The marginals are fitted as in Table~\ref{tab:toy-history}, but the target differs, so the values of the two tables are not comparable in size. The largest component of each row is in bold.}
\label{tab:toy-tokens}
\end{table}

\section{Consistency of the Decomposition}
\label{app:bounds}

The joint prediction and the single-source predictions come from separate forward passes. We derive what the four components measure when they are combined. Section~\ref{app:adds} holds for any fitted predictions. Section~\ref{app:one-joint} assumes calibration. Both concern the quantities as defined, not their estimation from a finite sample or the numerical tolerance of the solver.

\subsection{What Each Source Adds and Provides}
\label{app:adds}

\paragraph{Notation.}
We use $J_{12}$, $J_1$, $J_2$, and $J^\ast$ of Section~\ref{sec:method-pid} for a group of $N$ observations. Logarithms are to base 2 unless written as $\ln$. The cross-entropy of Eq.~\ref{eq:fit}, taken over the $N$ observations, and the correction $e_j$ are
\begin{align}
  \mathrm{CE}_j &= -\frac{1}{N} \sum_{a,y} P_{12}(y \mid a) \log q_j(y \mid a), \label{eq:ce} \\
  e_j &= J_j - \left(H(\bar{P}) - \mathrm{CE}_j\right). \label{eq:correction}
\end{align}

\begin{proposition}
\label{prop:kl}
For any fitted predictions $q_1, q_2 > 0$ and $i \neq j$,
\begin{equation}
  \label{eq:kl}
  \begin{aligned}
    & \Uni_i + \Syn + e_j \\
    &\quad = \frac{1}{N} \sum_{a} D_{\mathrm{KL}}\!\left(P_{12}(\cdot \mid a) \,\|\, q_j(\cdot \mid a)\right).
  \end{aligned}
\end{equation}
\end{proposition}
\begin{proof}
\textit{Step 1.} By Eqs.~\ref{eq:red} and~\ref{eq:uni},
\begin{equation*}
  \Uni_i = J_i - (J_1 + J_2 - J^\ast) = J^\ast - J_j.
\end{equation*}
\textit{Step 2.} Adding Eq.~\ref{eq:syn} cancels $J^\ast$:
\begin{equation}
  \label{eq:adds}
  \begin{aligned}
    \Uni_i + \Syn &= (J^\ast - J_j) + (J_{12} - J^\ast) \\
    &= J_{12} - J_j.
  \end{aligned}
\end{equation}
\textit{Step 3.} Adding Eq.~\ref{eq:correction} cancels $J_j$:
\begin{equation*}
  \Uni_i + \Syn + e_j = J_{12} - H(\bar{P}) + \mathrm{CE}_j.
\end{equation*}
\textit{Step 4.} By Eq.~\ref{eq:joint},
\begin{equation*}
  J_{12} - H(\bar{P}) = \frac{1}{N} \sum_{a,y} P_{12}(y \mid a) \log P_{12}(y \mid a).
\end{equation*}
\textit{Step 5.} Inserting this and Eq.~\ref{eq:ce} in Step 3,
\begin{align*}
  & \Uni_i + \Syn + e_j \\
  &\quad = \frac{1}{N} \sum_{a,y} P_{12}(y \mid a) \log \frac{P_{12}(y \mid a)}{q_j(y \mid a)}. \qedhere
\end{align*}
\end{proof}

\begin{corollary}
\label{cor:source}
Let $\mathrm{KL}_j$ be the right-hand side of Eq.~\ref{eq:kl}.

(i) For any fitted predictions $q_1, q_2 > 0$ and $i \neq j$,
\begin{align}
  \Red + \Uni_j &= J_j = J_{12} - \mathrm{KL}_j + e_j, \label{eq:provides} \\
  \Uni_i - \Uni_j &= J_i - J_j. \label{eq:difference}
\end{align}

(ii) If $\tau_j > 0$ and $\mathbf{b}_j$ attain the minimum of Eq.~\ref{eq:fit} with the $N$ observations as $\mathcal{T}$, then $e_j = 0$.
\end{corollary}
\begin{proof}[Proof of (i)]
By Eq.~\ref{eq:uni},
\begin{align*}
  \Red + \Uni_j &= \Red + (J_j - \Red) = J_j, \\
  \Uni_i - \Uni_j &= (J_i - \Red) - (J_j - \Red) = J_i - J_j.
\end{align*}
Inserting Eq.~\ref{eq:adds} in Eq.~\ref{eq:kl},
\begin{equation*}
  J_{12} - J_j + e_j = \mathrm{KL}_j,
\end{equation*}
which is the second equality of Eq.~\ref{eq:provides}.
\end{proof}
\begin{proof}[Proof of (ii)]
We omit $(y \mid a)$ in the sums.

\textit{Step 1 (optimality).} At the minimum, the derivatives of Eq.~\ref{eq:fit} with respect to $b_{j,y}$ and $1/\tau_j$ are zero:
\begin{align}
  & \sum_{a} (P_{12} - q_j) = 0 \quad \text{for all } y, \label{eq:foc-bias} \\
  & \sum_{a,y} (P_{12} - q_j) \ln P_{\mathcal{S}_j} = 0. \label{eq:foc-temp}
\end{align}
\textit{Step 2 (marginal).} Eq.~\ref{eq:foc-bias} gives $\sum_a q_j = N \bar{P}(y)$, so Eq.~\ref{eq:marginals} becomes
\begin{equation*}
  \widetilde{P}_j(a, y) = \bar{P}(y)\,\frac{q_j(y \mid a)}{N \bar{P}(y)} = \tfrac{1}{N}\, q_j(y \mid a).
\end{equation*}
\textit{Step 3 (information).} The marginals of $\widetilde{P}_j$ are then $\frac{1}{N}$ and $\bar{P}(y)$, so
\begin{align*}
  J_j &= \frac{1}{N} \sum_{a,y} q_j \log \frac{q_j}{\bar{P}(y)} \\
  &= H(\bar{P}) + \frac{1}{N} \sum_{a,y} q_j \log q_j.
\end{align*}
\textit{Step 4 (three zero terms).} Inserting Eq.~\ref{eq:log-fitted},
\begin{align*}
  & \sum_{a,y} (P_{12} - q_j) \ln q_j \\
  &\quad= \tfrac{1}{\tau_j} \underbrace{\textstyle\sum_{a,y} (P_{12} - q_j) \ln P_{\mathcal{S}_j}}_{=\,0 \text{ by Eq.~\ref{eq:foc-temp}}} \\
  &\qquad+ \textstyle\sum_{y} b_{j,y} \underbrace{\textstyle\sum_{a} (P_{12} - q_j)}_{=\,0 \text{ by Eq.~\ref{eq:foc-bias}}} \\
  &\qquad- \textstyle\sum_{a} \ln Z_j(a) \underbrace{\textstyle\sum_{y} (P_{12} - q_j)}_{=\,1-1\,=\,0} \\
  &\quad= 0.
\end{align*}
\textit{Step 5 (correction).} By Eq.~\ref{eq:correction} and Steps 3 and 4,
\begin{align*}
  e_j &= J_j - H(\bar{P}) + \mathrm{CE}_j \\
  &= \frac{1}{N} \sum_{a,y} (q_j - P_{12}) \log q_j = 0. \qedhere
\end{align*}
\end{proof}

\paragraph{Meaning of the three quantities.}
None of them depends on the minimum $J^\ast$.
\begin{itemize}
  \setlength{\itemsep}{0pt}
  \item $\Uni_i + \Syn$: how much the prediction changes when source $i$ is removed (Eq.~\ref{eq:kl}).
  \item $\Red + \Uni_j$: what source $j$ provides on its own (Eq.~\ref{eq:provides}).
  \item $\Uni_i - \Uni_j$: which source provides more (Eq.~\ref{eq:difference}).
\end{itemize}

\paragraph{Size of the correction.}
By Corollary~\ref{cor:source}(ii), $e_j$ only reflects the transfer of the map to the held-out fold and to the subset. Over every group, version, pairing, and source of all runs (5,100 comparisons), $|e_j|$ is 0.008 bits on average, with a 95th percentile of 0.025 and a maximum of 0.059. On the controlled benchmark, where the groups are smaller, it is 0.04 on average and at most 0.15. For image vs.\ all text on the current answer, $\mathrm{KL}_j$ falls from 0.57 to 0.09 (MathVerse) and from 0.87 to 0.17 bits (SciVerse) in Gemma, and from 0.20 to 0.04 and from 0.19 to 0.03 in Qwen, between the reading before any reasoning and the last tenth, close to $\Uni_{\Img} + \Syn$ in Section~\ref{sec:answer}.

\subsection{The Components as the PID of One Joint Distribution}
\label{app:one-joint}

\paragraph{Setting.}
The $N$ observations are the population of a group, and the fitted maps are fixed. As in Section~\ref{sec:method-pid}, $A$ is uniform over the observations,
\begin{equation*}
  Y \mid A \sim P_{12}(\cdot \mid A), \qquad T_i = q_i(\cdot \mid A).
\end{equation*}
If $\widetilde{P}_1$ and $\widetilde{P}_2$ were the marginals of the joint prediction itself, as in \citet{liang2023quantifying}, this prediction would belong to $\Delta$, and $\Syn \ge 0$ would follow from Eq.~\ref{eq:syn}. Here they come from separate forward passes, so we need an assumption.

\begin{assumption}[Calibration]
\label{ass:calibration}
For $i \in \{1, 2\}$ and all $t$ and $y$,
\begin{equation*}
  P(Y = y \mid T_i = t) = t(y).
\end{equation*}
\end{assumption}

That is, among all observations with the same fitted prediction, the joint prediction is on average equal to it. Below, $J^\ast(M_1, M_2)$ is the minimum of Eq.~\ref{eq:broja} for source--target marginals $M_1$ and $M_2$, and $\MI_{M_i}$ is the information in $M_i$.

\begin{lemma}
\label{lem:split}
Divide each source value $x$ of $M_i$ into copies $x'$ with weights $k_i(x') \ge 0$ that sum to one over the copies of $x$:
\begin{equation*}
  M'_i(x', y) = k_i(x')\, M_i(x, y).
\end{equation*}
Then $\MI_{M'_i} = \MI_{M_i}$ and $J^\ast(M'_1, M'_2) = J^\ast(M_1, M_2)$.
\end{lemma}
\begin{proof}
\textit{Information.} Copies keep the conditional distribution, $M'_i(y \mid x') = M_i(y \mid x)$, and the target marginal $M_i(y)$, so
\begin{align*}
  \MI_{M'_i} &= \sum_{x,y} \Big[\sum_{x'} k_i(x')\Big] M_i(x, y) \log \frac{M_i(y \mid x)}{M_i(y)} \\
  &= \MI_{M_i},
\end{align*}
where the inner sum is over the copies $x'$ of $x$.

\textit{Minimum, $\ge$.} Merging the copies maps any $Q'$ with marginals $M'_1, M'_2$ to a $Q$ with marginals $M_1, M_2$. By the data processing inequality,
\begin{equation*}
  \MI_{Q'} \ge \MI_Q \ge J^\ast(M_1, M_2).
\end{equation*}

\textit{Minimum, $\le$.} Let $Q$ attain $J^\ast(M_1, M_2)$, and let
\begin{equation*}
  Q'(x'_1, x'_2, y) = k_1(x'_1)\, k_2(x'_2)\, Q(x_1, x_2, y).
\end{equation*}
Its marginals are $M'_1$ and $M'_2$, since the weights sum to one. It divides the values $(x_1, x_2)$ of $Q$ into copies with weights $k_1 k_2$, so by the first part
\begin{equation*}
  J^\ast(M'_1, M'_2) \le \MI_{Q'} = \MI_Q = J^\ast(M_1, M_2). \qedhere
\end{equation*}
\end{proof}

\begin{proposition}
\label{prop:joint}
Under Assumption~\ref{ass:calibration}, there is a joint distribution $\hat{P}$ of $(\hat{X}_1, \hat{X}_2, Y)$, where $\hat{X}_i = (T_i, W_i)$ with $W_i$ independent of $(T_i, Y)$, that has total information $J_{12}$ and whose PID \citep{bertschinger2014quantifying} is $(\Red, \Uni_1, \Uni_2, \Syn)$. In particular, all four components are nonnegative. Moreover, $\Red$ and $\Uni_i$ are the redundancy and the unique information that the fitted predictions $T_1$ and $T_2$ provide about $Y$.
\end{proposition}
\begin{proof}
\textit{Step 1 (construction).} Number the observations by $\nu(a) \in \{0, \dots, m-1\}$ with $m > N$. Draw $W_1$ uniformly from $\{0, \dots, m-1\}$, independently of $(A, Y)$, and let
\begin{equation*}
  W_2 = (\nu(A) - W_1) \bmod m.
\end{equation*}
Given $(A, Y)$, each $W_i$ is uniform, and $T_i$ is a function of $A$. Hence $W_i$ is independent of $(T_i, Y)$, and
\begin{equation}
  \label{eq:hat-marginal}
  \hat{P}_i((t, w), y) = \tfrac{1}{m}\, P(T_i = t, Y = y).
\end{equation}

\textit{Step 2 (total information).} $(\hat{X}_1, \hat{X}_2)$ determines $A$, because $\nu(A) = (W_1 + W_2) \bmod m$. Given $A$, it is independent of $Y$. Hence
\begin{equation*}
  \MI_{\hat{P}}(\hat{X}_1, \hat{X}_2; Y) = \MI(A; Y) = J_{12}.
\end{equation*}

\textit{Step 3 (marginals).} By Assumption~\ref{ass:calibration},
\begin{equation*}
  \frac{1}{N} \sum_{a} q_i(y \mid a) = \mathbb{E}[T_i(y)] = \bar{P}(y).
\end{equation*}
Let $t_a = q_i(\cdot \mid a)$, and let $N_t$ be the number of observations with $T_i = t$. Then
\begin{equation*}
  P(T_i = t, Y = y) = \tfrac{N_t}{N}\, t(y),
\end{equation*}
and Eq.~\ref{eq:marginals} becomes
\begin{align*}
  \widetilde{P}_i(a, y) &= \tfrac{1}{N}\, q_i(y \mid a) \\
  &= \tfrac{1}{N_{t_a}}\, P(T_i = t_a, Y = y).
\end{align*}

\textit{Step 4 (components).} By Eq.~\ref{eq:hat-marginal} and Step 3, $\hat{P}_i$ and $\widetilde{P}_i$ are both copies of the distribution of $(T_i, Y)$, with weights $\frac{1}{m}$ and $\frac{1}{N_t}$. Lemma~\ref{lem:split} gives
\begin{align*}
  \MI_{\hat{P}_i} &= \MI_{\widetilde{P}_i} = J_i, \\
  J^\ast(\hat{P}_1, \hat{P}_2) &= J^\ast(\widetilde{P}_1, \widetilde{P}_2) = J^\ast.
\end{align*}
With Step 2, $\hat{P}$ has the same $J_1$, $J_2$, $J_{12}$, and $J^\ast$, and by Eqs.~\ref{eq:red}--\ref{eq:syn} the same four components. The components of a PID are nonnegative \citep{bertschinger2014quantifying}.

\textit{Step 5 (fitted predictions).} Let $M_i$ be the distribution of $(T_i, Y)$. By Step 3, $\widetilde{P}_i$ consists of copies of $M_i$, so Lemma~\ref{lem:split} gives
\begin{equation*}
  \MI(T_i; Y) = J_i, \qquad J^\ast(M_1, M_2) = J^\ast.
\end{equation*}
The PID of $(T_1, T_2, Y)$ therefore has redundancy and unique information
\begin{align*}
  \MI(T_1; Y) + \MI(T_2; Y) - J^\ast(M_1, M_2) &= \Red, \\
  \MI(T_i; Y) - \Red &= \Uni_i. \qedhere
\end{align*}
\end{proof}

\paragraph{Calibration check.}
The observations of a group are sorted by $q_i(y \mid a)$ and split into ten bins of equal size, and the mean of $q_i$ is compared with the mean of the joint prediction in each bin. Averaged over bins and options, the difference is 0.014 in probability on average over the same 5,100 comparisons and at most 0.051.

\subsection{What Is Counted}
\label{app:counted}

\paragraph{A source that always disagrees.}
Let the target have two equally likely values, let the joint prediction be certain of a value $y_a$, and let source $i$ always favor the other value, $P_i(y_a \mid a) = \varepsilon$ with $0 < \varepsilon < \frac{1}{2}$.

\textit{Without the fit}, the information computed as in Eq.~\ref{eq:joint} is positive, although the source contradicts the joint prediction:
\begin{equation*}
  1 + \varepsilon \log \varepsilon + (1 - \varepsilon) \log (1 - \varepsilon) > 0.
\end{equation*}

\textit{With the fit}, equal biases are optimal by symmetry, and the cross-entropy is
\begin{equation*}
  \mathrm{CE}_i = \log\!\left[1 + \left(\tfrac{1 - \varepsilon}{\varepsilon}\right)^{1/\tau_i}\right] > 1.
\end{equation*}
It decreases in $\tau_i$ towards 1, so the best fit is the limit
\begin{equation*}
  \tau_i \to \infty, \qquad q_i(y \mid a) \to \tfrac{1}{2}, \qquad J_i \to 0.
\end{equation*}
On its own, the source does not support the joint prediction and is not credited. If it contributes only in combination with the other source, this contribution is counted in $\Syn$.

\paragraph{Reading the components.}
\begin{itemize}
  \setlength{\itemsep}{0pt}
  \item $\Red$ and $\Uni_i$ describe what the fitted predictions express. Both sources contain the stem and the options, which count as redundant, so $\Red$ is read relative to the stem-only baseline $J_\emptyset$. This is $J_i$ for $\mathcal{S}_i = \emptyset$, obtained by applying Eqs.~\ref{eq:fitted}--\ref{eq:marginals} to $P_\emptyset$.
  \item $\Syn$ is what neither fitted prediction expresses. On the controlled benchmark before any reasoning, it is 0.69 bits on \textsc{Syn} and 0.06--0.15 on the other sets (Table~\ref{tab:toy}).
  \item A negative $\Syn$ cannot occur under calibration in the population, so it indicates miscalibration or sampling error.
\end{itemize}

\section{Short Chains and Robustness}
\label{app:short-robust}

\subsection{Short Chains}
\label{sec:short}

\begin{table}[t]
\centering
\small
\setlength{\tabcolsep}{3.4pt}
\begin{tabular}{@{}lrrrrr@{}}
\toprule
 & $\Uni_1$ & $\Uni_2$ & $\Red$ & $\Syn$ & Stem \\
\midrule
\multicolumn{6}{@{}l}{\textit{MathVerse}} \\
Answer, before: $\Img$ vs.\ $C$ & 0.03 & 0.05 & 0.29 & 0.26 & 0.12 \\
Answer, after: $\Img$ vs.\ $\{C,\Hst\}$ & 0.00 & 0.73 & 0.24 & 0.19 & 0.09 \\
Answer, after: $\{\Img,C\}$ vs.\ $\Hst$ & 0.00 & 0.34 & 0.48 & 0.34 & 0.09 \\
Next step: $\{\Img,C\}$ vs.\ $\Hst$ & 0.00 & 0.21 & 0.24 & 0.06 & 0.07 \\
\midrule
\multicolumn{6}{@{}l}{\textit{SciVerse}} \\
Answer, before: $\Img$ vs.\ $C$ & 0.03 & 0.03 & 0.27 & 0.10 & 0.19 \\
Answer, after: $\Img$ vs.\ $\{C,\Hst\}$ & 0.00 & 0.79 & 0.32 & 0.06 & 0.20 \\
Answer, after: $\{\Img,C\}$ vs.\ $\Hst$ & 0.00 & 0.54 & 0.50 & 0.13 & 0.20 \\
Next step: $\{\Img,C\}$ vs.\ $\Hst$ & 0.00 & 0.31 & 0.38 & 0.04 & 0.21 \\
\bottomrule
\end{tabular}
\caption{Decomposition for LLaVA-OV-2.5-4B, in bits.
``Before'' is the reading before any reasoning, and
``after'' joins all later readings.
Stem: information that the stem-only condition provides.}
\label{tab:llava}
\end{table}

About half of the chains of LLaVA have at most two steps,
so we pool all readings after the first step into one group
(Table~\ref{tab:llava}).
As in Gemma and Qwen, the unique information of the image
vanishes after reasoning, while all text provides
0.73 and 0.79 bits of unique information about the current
answer on MathVerse and SciVerse, respectively.
The history alone provides 0.34 and 0.54 bits beyond the
inputs, whereas the inputs provide no unique information
beyond the history.
The unique information of the history is lower than in the
last tenth of the longer chains, as expected when early
and late readings are pooled.

The most probable option agrees with the direct answer in
only 65\% and 63\% of the readings.
The information in the joint prediction increases from
0.63 and 0.43 bits before reasoning to 1.16 and 1.17 bits
afterwards, of which the inputs alone provide only
41\% and 43\% (0.48 and 0.50 bits).
The shift from the inputs to the history is thus not
specific to long chains.

\subsection{Robustness}
\label{sec:robustness}

\paragraph{Estimation and target construction.}
Appendix~\ref{app:results} reports robustness checks
in detail.
Permuting a source across observations yields at most
0.01 bits of information.
Restricting the analysis to chains with at least ten steps
preserves the decline in what the image adds to the text
in all four runs.
Alternative scoring of the next-step candidates changes
the magnitude but not the overall trends of the components
(Table~\ref{tab:score}).

\paragraph{Results without fitting.}
We repeat the decomposition without any fitted parameter, dividing out the stem-only prediction instead. Table~\ref{tab:nofit} shows the same redistribution in all four runs: $\Uni_{\Img}$ falls to zero, $\Uni_{\Img}+\Syn$ declines, and $\Uni_{\Hst}$ rises from zero to at least 0.53 bits. Fitting affects the size of the components, mainly in Gemma, but not these trends. The trend of $\Red$ in Gemma does depend on fitting, because confident image-only predictions contribute information without it even when they disagree with the joint prediction. Our conclusions therefore do not rely on the trend of $\Red$.

\begin{table}[t]
\centering
\small
\setlength{\tabcolsep}{3pt}
\begin{tabular}{llccc}
\toprule
Run & Fit & $\Uni_{\Img}$ & $\Uni_{\Img}+\Syn$ & $\Uni_{\Hst}$ \\
\midrule
Gemma, & yes & 0.14 $\to$ 0.00 & 0.54 $\to$ 0.10 & 0.00 $\to$ 0.98 \\
MathVerse & no & 0.20 $\to$ 0.00 & 0.32 $\to$ 0.02 & 0.00 $\to$ 0.54 \\
Gemma, & yes & 0.09 $\to$ 0.00 & 0.87 $\to$ 0.19 & 0.00 $\to$ 1.03 \\
SciVerse & no & 0.21 $\to$ 0.00 & 0.30 $\to$ 0.02 & 0.00 $\to$ 0.53 \\
Qwen, & yes & 0.09 $\to$ 0.00 & 0.20 $\to$ 0.04 & 0.00 $\to$ 0.84 \\
MathVerse & no & 0.09 $\to$ 0.00 & 0.18 $\to$ 0.03 & 0.00 $\to$ 0.92 \\
Qwen, & yes & 0.07 $\to$ 0.00 & 0.19 $\to$ 0.04 & 0.00 $\to$ 0.83 \\
SciVerse & no & 0.10 $\to$ 0.00 & 0.17 $\to$ 0.03 & 0.00 $\to$ 1.05 \\
\bottomrule
\end{tabular}
\caption{Current answer with and without the fit, in bits, from before reasoning to the last tenth of the chain, all versions together. $\Uni_{\Img}$ and $\Uni_{\Img}+\Syn$: image vs.\ all text. $\Uni_{\Hst}$: inputs vs.\ history.}
\label{tab:nofit}
\end{table}

\paragraph{Truncated chains and stated answers.}
We retain only chains that terminate naturally, excluding
those that reach the token limit or are cut at
``Alternatively'', and exclude readings whose history
already states an answer.
From before reasoning to the last tenth,
$\Uni_{\Img}+\Syn$ still decreases from
0.55 to 0.08 and from 0.90 to 0.21 bits in Gemma
(MathVerse and SciVerse), and from 0.26 to 0.03
and from 0.24 to 0.02 bits in Qwen.

From the first to the last tenth, the information that
the inputs add to the history decreases from
0.57 to 0.12 and from 1.03 to 0.35 bits in Gemma,
and from 0.27 to 0.05 and from 0.33 to 0.03 bits in Qwen.
Conversely, the information that the history adds,
$\Uni_{\Hst}+\Syn$, increases from
0.42 to 1.59 and from 0.40 to 1.49 bits in Gemma,
and from 0.04 to 1.17 and from 0.08 to 1.01 bits in Qwen.

These checks support the redistribution of predictive
information along the chain under our source-removal
conditions, rather than causal information transfer
or reasoning correctness
(Appendix~\ref{app:bounds}).

\section{Additional Results}
\label{app:results}

\paragraph{Benchmark versions.}
Table~\ref{tab:versions} gives the unique information of the image and of the context in each version. For the current answer, in Text Dominant of MathVerse, $\Uni_{C}$ is higher than $\Uni_{\Img}$ in all three models; in Vision Dominant, $\Uni_{C}$ falls to 0.00, while $\Uni_{\Img}$ rises to 0.54, 0.21, and 0.30 bits in Gemma, Qwen, and LLaVA, respectively. The first step of the chain shows the same shift on MathVerse: in Text Dominant, the context dominates, and in Vision Dominant, the image dominates ($\Uni_{\Img}$ is 0.04--0.10 and $\Uni_{C}$ at most 0.01 bits).

\begin{table*}[t]
\centering
\small
\setlength{\tabcolsep}{2.6pt}
\begin{tabular}{@{}ll*{16}{r}@{}}
\toprule
 & & \multicolumn{8}{c}{\textit{MathVerse}} & \multicolumn{8}{c}{\textit{SciVerse}} \\
\cmidrule(lr){3-10} \cmidrule(l){11-18}
 & & \multicolumn{2}{c}{Text Dom.} & \multicolumn{2}{c}{Text Lite} & \multicolumn{2}{c}{Vis.\ Int.} & \multicolumn{2}{c}{Vis.\ Dom.} & \multicolumn{2}{c}{Know.-rich} & \multicolumn{2}{c}{Know.-lite} & \multicolumn{2}{c}{Know.-free} & \multicolumn{2}{c}{Vis.-rich} \\
Target & Model & $\Uni_{\Img}$ & $\Uni_{C}$ & $\Uni_{\Img}$ & $\Uni_{C}$ & $\Uni_{\Img}$ & $\Uni_{C}$ & $\Uni_{\Img}$ & $\Uni_{C}$ & $\Uni_{\Img}$ & $\Uni_{C}$ & $\Uni_{\Img}$ & $\Uni_{C}$ & $\Uni_{\Img}$ & $\Uni_{C}$ & $\Uni_{\Img}$ & $\Uni_{C}$ \\
\midrule
Current answer & Gemma & 0.00 & \textbf{0.23} & \textbf{0.09} & 0.03 & \textbf{0.17} & 0.00 & \textbf{0.54} & 0.00 & 0.01 & \textbf{0.18} & 0.03 & \textbf{0.08} & \textbf{0.18} & 0.00 & \textbf{0.36} & 0.00 \\
 & Qwen & 0.03 & \textbf{0.06} & \textbf{0.07} & 0.01 & \textbf{0.10} & 0.00 & \textbf{0.21} & 0.00 & \textbf{0.04} & 0.03 & \textbf{0.06} & 0.02 & \textbf{0.10} & 0.01 & \textbf{0.12} & 0.01 \\
 & LLaVA & 0.00 & \textbf{0.27} & 0.01 & \textbf{0.09} & 0.04 & 0.04 & \textbf{0.30} & 0.00 & 0.01 & \textbf{0.08} & 0.02 & \textbf{0.06} & \textbf{0.04} & 0.02 & \textbf{0.06} & 0.01 \\
\midrule
Next step & Gemma & 0.00 & \textbf{0.10} & \textbf{0.04} & 0.03 & \textbf{0.09} & 0.01 & \textbf{0.09} & 0.00 & 0.01 & \textbf{0.08} & 0.02 & \textbf{0.07} & \textbf{0.05} & 0.03 & \textbf{0.06} & 0.02 \\
 & Qwen & 0.01 & \textbf{0.09} & 0.03 & 0.03 & \textbf{0.08} & 0.01 & \textbf{0.10} & 0.01 & 0.02 & \textbf{0.04} & 0.02 & \textbf{0.04} & 0.02 & \textbf{0.04} & 0.03 & 0.03 \\
 & LLaVA & 0.01 & \textbf{0.04} & 0.02 & 0.02 & \textbf{0.04} & 0.01 & \textbf{0.04} & 0.01 & 0.01 & \textbf{0.04} & 0.02 & \textbf{0.03} & 0.01 & \textbf{0.03} & 0.01 & \textbf{0.03} \\
\bottomrule
\end{tabular}
\caption[Unique information of the image and of the context by version.]{Information that is unique to the image ($\Uni_{\Img}$) and to the context ($\Uni_{C}$), in bits. The current answer is read before any reasoning, and the next step is the first step of the chain. Within each benchmark, the versions are ordered from left to right, from the most text-based to the most image-based.}
\label{tab:versions}
\end{table*}

\paragraph{Noise floor.}
We permute each source over the samples, fit the map of Eq.~\ref{eq:fitted} again, and recompute $J_i$, 100 times per group. The 95th percentile of the permuted values is at most 0.01 bits in every group of every run. The observed $J_i$ exceeds this percentile for both sources everywhere except in six groups: for the next step of Qwen on Vision Dominant, the context alone is not distinguishable from noise in the seventh, eighth, and tenth tenth of the chain ($C$ vs.\ $\Hst$ and $C$ vs.\ $\{\Img,\Hst\}$). Standard deviations over the 20 subsets are at most 0.11 bits.

\paragraph{Chains of different length.}
A short chain has no reading in some of the tenths, so the groups of Figure~\ref{fig:answer} do not contain exactly the same chains. We repeat the analysis with only those chains that have at least ten readings after the start. Every group then contains the same chains (1,559 and 2,468 in Gemma, 1,361 and 2,907 in Qwen, for MathVerse and SciVerse). What the image adds to the context and the history, $\Uni_{\Img} + \Syn$, falls from 0.51 to 0.11 and from 0.66 to 0.17 bits in Gemma, and from 0.15 to 0.06 and from 0.15 to 0.05 in Qwen, between the reading before any reasoning and the last tenth. The information that the image alone provides, $\Uni_{\Img} + \Red$, falls from 0.73 to 0.07 and from 0.68 to 0.14 bits in Gemma, but only from 0.18 to 0.13 and from 0.37 to 0.34 in Qwen. The agreement between the image-only and the joint prediction falls from 78\% to 36\% and from 71\% to 43\% in Gemma, and from 77\% to 47\% and from 76\% to 54\% in Qwen. The results of Section~\ref{sec:answer} therefore hold on the same chains.

\paragraph{Predictions without the history.}
Two effects can lower the information that the image alone provides, $J_1$, under the fitted marginals: the image-only prediction can deviate from the joint prediction, and the fit can flatten it. Table~\ref{tab:agreement} reports them separately for the current answer. The agreement and the divergences compare the original predictions, before any fit. The agreement on the most probable option falls along the chain in all four runs, and the Jensen--Shannon divergence and the Kullback--Leibler divergence rise. The cross-entropy rises in Gemma and changes little in Qwen, because it is the sum of the divergence and the entropy of the joint prediction, and this entropy falls as the answer of Qwen becomes more certain. Cohen's $\kappa$ remains positive at every position, so the image-only prediction agrees with the joint prediction more often than expected by chance throughout the chain.

The information shows how the fit acts on this deviation. Without the fit, the information from the image is nearly constant along the chain (1.19 and 1.14 bits before the reasoning and in the last tenth of Gemma on MathVerse), although the agreement halves. It therefore does not register that the two predictions diverge. With the fit, it falls from 0.76 to 0.08 bits. The temperature rises at the same time from 1.7 to 6.1, so the prediction from the image is flattened where it no longer predicts the joint prediction. In Qwen, the temperature stays between 1.1 and 1.3 at the positions shown, and the fit lowers the information by at most 0.15 bits, compared with up to 1.36 bits in Gemma.

\begin{figure*}[t]
\centering
\includegraphics[width=\textwidth]{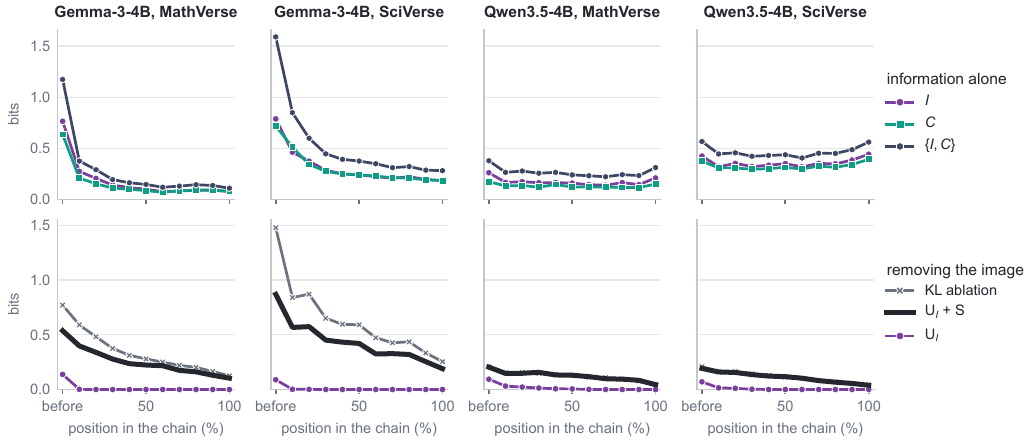}
\caption{Controls for the current answer, all versions together. Top: information about the current answer that the image, the context, and both together provide without the history. Bottom: effect of removing the image when the context and the history are visible, measured by an ablation of the original predictions and by $\Uni_{\Img} + \Syn$, together with the part $\Uni_{\Img}$ that the image provides alone.}
\label{fig:controls}
\end{figure*}

The same table contains the predictions from the context alone and from the image and the context together. Their agreement with the joint prediction and their information follow the same course as those of the image (Figure~\ref{fig:controls}, top). The decline is thus common to all predictions that do not contain the history, and it reflects the change of the answer.

\paragraph{Ablation of the image.}
A simple ablation compares the original predictions of the model with and without the image, $\mathrm{KL}(P_{\{\Img,C,\Hst\}} \,\|\, P_{\{C,\Hst\}})$, averaged over the observations of a group. It uses neither the fit nor the decomposition. From the reading before any reasoning to the last tenth, it falls from 0.77 to 0.12 and from 1.48 to 0.25 bits in Gemma, and from 0.21 to 0.05 and from 0.21 to 0.04 in Qwen (Figure~\ref{fig:controls}, bottom). In Qwen, it almost coincides with $\Uni_{\Img} + \Syn$. In Gemma, it is larger, since the fit removes differences in confidence between the two predictions, but it has the same course. The ablation and $\Uni_{\Img} + \Syn$ thus agree on how much the image adds. The decomposition splits this amount into the part that the image provides alone and the part that needs the text. Between the reading before any reasoning and the fifth tenth, the share of $\Uni_{\Img}$ falls from 10--46\% to at most 4\%. Without the fit, it falls from 62\% to 17\% in Gemma on MathVerse, from 49\% to 11\% in Qwen on MathVerse, and from 61\% to 1\% in Qwen on SciVerse, but only from 70\% to 65\% in Gemma on SciVerse, where $\Uni_{\Img}$ vanishes by the last tenth.

\begin{table*}[t]
\centering
\footnotesize
\setlength{\tabcolsep}{4pt}
\begin{tabular}{llrrrrrrrrrrrrr}
\toprule
 & & \multicolumn{3}{c}{Top-1 agreement} & \multicolumn{4}{c}{Image only vs.\ joint} & \multicolumn{5}{c}{Information} & \\
\cmidrule(lr){3-5} \cmidrule(lr){6-9} \cmidrule(lr){10-14}
Run & Position & $\Img$ & $C$ & $\{\Img,C\}$ & $\kappa$ & JSD & CE & KL & $\Img$, no fit & $\Img$ & $C$ & $\{\Img,C\}$ & Joint & $\tau_{\Img}$ \\
\midrule
\multirow{4}{*}{\shortstack[l]{Gemma\\MathVerse}} & Before reasoning & 77 & 71 & 100 & 0.69 & 0.10 & 1.39 & 0.60 & 1.19 & 0.76 & 0.64 & 1.17 & 1.17 & 1.7 \\
 & First tenth & 52 & 49 & 62 & 0.36 & 0.24 & 2.70 & 1.59 & 1.13 & 0.27 & 0.21 & 0.38 & 0.81 & 3.1 \\
 & Fifth tenth & 39 & 39 & 46 & 0.19 & 0.34 & 3.44 & 2.34 & 1.16 & 0.10 & 0.09 & 0.15 & 0.83 & 5.3 \\
 & Last tenth & 36 & 39 & 42 & 0.14 & 0.43 & 3.46 & 2.79 & 1.14 & 0.08 & 0.08 & 0.11 & 1.29 & 6.1 \\
\midrule
\multirow{4}{*}{\shortstack[l]{Gemma\\SciVerse}} & Before reasoning & 74 & 71 & 100 & 0.64 & 0.19 & 1.89 & 1.49 & 1.62 & 0.79 & 0.72 & 1.59 & 1.59 & 2.7 \\
 & First tenth & 62 & 65 & 78 & 0.48 & 0.25 & 2.65 & 1.97 & 1.47 & 0.46 & 0.51 & 0.85 & 1.24 & 3.4 \\
 & Fifth tenth & 50 & 51 & 58 & 0.32 & 0.37 & 3.94 & 3.22 & 1.49 & 0.24 & 0.24 & 0.38 & 1.17 & 5.3 \\
 & Last tenth & 46 & 44 & 50 & 0.26 & 0.46 & 4.12 & 3.81 & 1.54 & 0.19 & 0.18 & 0.28 & 1.64 & 6.2 \\
\midrule
\multirow{4}{*}{\shortstack[l]{Qwen\\MathVerse}} & Before reasoning & 79 & 65 & 100 & 0.69 & 0.03 & 1.68 & 0.12 & 0.28 & 0.26 & 0.17 & 0.38 & 0.38 & 1.1 \\
 & First tenth & 66 & 62 & 82 & 0.51 & 0.04 & 1.81 & 0.15 & 0.21 & 0.17 & 0.13 & 0.27 & 0.31 & 1.1 \\
 & Fifth tenth & 61 & 58 & 73 & 0.44 & 0.07 & 1.82 & 0.28 & 0.24 & 0.16 & 0.12 & 0.24 & 0.40 & 1.3 \\
 & Last tenth & 49 & 47 & 57 & 0.29 & 0.28 & 1.79 & 1.05 & 0.26 & 0.21 & 0.15 & 0.31 & 1.23 & 1.1 \\
\midrule
\multirow{4}{*}{\shortstack[l]{Qwen\\SciVerse}} & Before reasoning & 79 & 71 & 100 & 0.71 & 0.03 & 1.51 & 0.15 & 0.51 & 0.42 & 0.37 & 0.57 & 0.57 & 1.2 \\
 & First tenth & 69 & 65 & 83 & 0.57 & 0.05 & 1.68 & 0.22 & 0.43 & 0.32 & 0.31 & 0.45 & 0.54 & 1.2 \\
 & Fifth tenth & 62 & 59 & 70 & 0.48 & 0.12 & 1.66 & 0.48 & 0.50 & 0.35 & 0.31 & 0.44 & 0.79 & 1.3 \\
 & Last tenth & 57 & 54 & 63 & 0.41 & 0.26 & 1.57 & 1.02 & 0.52 & 0.44 & 0.39 & 0.56 & 1.46 & 1.1 \\
\bottomrule
\end{tabular}
\caption{Predictions without the history compared with the joint prediction (all sources visible) for the current answer, all versions together. Before the reasoning, the history is empty, so $\{\Img,C\}$ is the joint prediction. Top-1 agreement: readings in which both give the same most probable option (\%); the 95\% bootstrap intervals over chains for $\Img$ are within $\pm 3$ points. $\kappa$: Cohen's $\kappa$ of the most probable options. JSD: Jensen--Shannon divergence. CE and KL: cross-entropy and Kullback--Leibler divergence of the image-only prediction from the joint prediction. Information: $J_i$ for each set of sources with the fitted marginals, for the image also without the fit, and $J_{12}$ (Joint). $\tau_{\Img}$: median fitted temperature over the folds. JSD, CE, KL, and the information are in bits.}
\label{tab:agreement}
\end{table*}

\paragraph{Marginals without the fit.}
As an alternative to the fitted marginals, we divide each prediction by the prediction of the stem-only condition and renormalize,
\begin{equation}
  \label{eq:q0}
  \tilde{P}_{\mathcal{S}}(y \mid a) \propto P_{\mathcal{S}}(y \mid a) \, / \, P_{\emptyset}(y \mid a),
\end{equation}
for the joint condition and for both sources, and use $\tilde{P}_{\mathcal{S}_i}$ in place of $q_i$. This removes the preference for some target values that the stem and the options induce. It does not test whether a source predicts the joint prediction. For image vs.\ all text, the unique components of the two variants are highly correlated over versions and positions in the runs of Qwen and Gemma (at least 0.83 for both targets), and $\Uni_{\Img}$ again falls to zero while the unique information of the text rises. In Gemma on SciVerse, the fall is slower (0.21, 0.11, 0.05, and 0.00 bits before the reasoning and in the first, fifth, and last tenth). $\Red$ does not agree in Gemma: it rises along the chain (0.42 to 0.56 bits on MathVerse) instead of falling. Without the fit, a confident prediction from the image counts as information even when it contradicts the joint prediction, as described in Section~\ref{sec:method-pid}.

\paragraph{Numbers in the steps.}
The next-step target measures which sources allow the model to tell its step from other sentences. To see how the sources affect the content of a step, we look at the numbers in the generated steps. For each token of a step, we measure how much its log-probability drops when one source is removed while the history stays visible. No decomposition is involved. A number is \textit{new} if it occurs neither in the prompt nor earlier in the chain, and \textit{known} otherwise. Numbers are found with a regular expression, and the numbering of lists and steps is skipped. New numbers include values read from the image, results of a calculation, and constants. They occur in 15--31\% of the steps in the first third of the chain and in 11--20\% in the last third.

Table~\ref{tab:numbers} shows the drops. In the first third, removing the image lowers the log-probability of new numbers by 0.71--1.63 nats per token, about three to five times as much as that of the other words. In the last third, the drop is 0.04--0.21. In the most image-based versions, it falls from 0.78--1.97 to 0.06--0.27. Known numbers depend more on the context than on the image in the first third, and on neither by more than 0.07 nats in the last. The effect of the image on the numbers in a step is thus concentrated at the start of the chain, as is the unique information of the inputs about the next step (Section~\ref{sec:nextstep}). It is also visible where the step-level target shows no unique information of the image, because the previous steps already identify the true step among the candidates.

\begin{table}[t]
\centering
\footnotesize
\setlength{\tabcolsep}{4pt}
\begin{tabular}{@{}lrrrrrr@{}}
\toprule
 & \multicolumn{3}{c}{Without image} & \multicolumn{3}{c}{Without context} \\
\cmidrule(lr){2-4} \cmidrule(l){5-7}
Third of the chain & 1st & 2nd & 3rd & 1st & 2nd & 3rd \\
\midrule
\multicolumn{7}{@{}l}{\textit{Qwen, MathVerse}} \\
New numbers & 0.86 & 0.14 & 0.04 & 0.08 & 0.01 & 0.00 \\
Known numbers & 0.09 & 0.02 & 0.01 & 0.30 & 0.03 & 0.00 \\
Other words & 0.26 & 0.09 & 0.05 & 0.16 & 0.03 & 0.02 \\
\midrule
\multicolumn{7}{@{}l}{\textit{Qwen, SciVerse}} \\
New numbers & 0.71 & 0.32 & 0.16 & 0.01 & 0.01 & 0.01 \\
Known numbers & 0.08 & 0.03 & 0.02 & 0.21 & 0.02 & 0.01 \\
Other words & 0.20 & 0.08 & 0.05 & 0.18 & 0.06 & 0.04 \\
\midrule
\multicolumn{7}{@{}l}{\textit{Gemma, MathVerse}} \\
New numbers & 1.06 & 0.27 & 0.05 & 0.13 & 0.03 & 0.02 \\
Known numbers & 0.14 & 0.04 & 0.02 & 0.32 & 0.05 & 0.02 \\
Other words & 0.24 & 0.08 & 0.03 & 0.19 & 0.05 & 0.03 \\
\midrule
\multicolumn{7}{@{}l}{\textit{Gemma, SciVerse}} \\
New numbers & 1.63 & 0.84 & 0.21 & 0.07 & 0.06 & 0.05 \\
Known numbers & 0.25 & 0.11 & 0.04 & 0.55 & 0.15 & 0.06 \\
Other words & 0.34 & 0.15 & 0.06 & 0.40 & 0.16 & 0.08 \\
\bottomrule
\end{tabular}
\caption{Drop in the log-probability of the generated tokens when one source is removed, in nats per token, with the history visible and all versions together. New numbers occur neither in the prompt nor earlier in the chain, so the context cannot state them. The 95\% bootstrap intervals over chains are within $\pm$0.13 for new numbers and $\pm$0.06 for the other rows.}
\label{tab:numbers}
\end{table}

\paragraph{Scoring of the candidates.}
The next-step prediction is the softmax of the mean token log-probabilities (Eq.~\ref{eq:step}). The mean makes this distribution flat: in the last tenth, the true step is ranked first for at least 94\% of the observations, but the joint prediction contains only 0.55--0.88 of the two bits that four candidates allow. The size of the next-step values therefore depends on the scoring. Table~\ref{tab:score} repeats the analysis with a sharper softmax, whose temperature $T$ divides the log-probabilities, and with the summed instead of the mean log-probability. The information in the joint prediction then rises to up to 1.98 bits, and all values become larger. Their course stays the same. For every scoring and every run, what the inputs add to the history and what the image adds to all text fall from the first to the fifth and to the last tenth, where at most 0.02 bits remain. In the first tenth, $\Uni_{\Img}$ for image vs.\ all text is at most 0.03 bits for $T = 0.2$ and for the summed log-probability, so the absence of unique information from the image in this pairing does not depend on the scoring either. The conclusions about the next step rest on this course and on comparisons under the same scoring, and not on the size of the values.

\begin{table}[t]
\centering
\footnotesize
\setlength{\tabcolsep}{2.5pt}
\begin{tabular}{@{}lrrrrrrrr@{}}
\toprule
 & \multicolumn{2}{c}{Joint} & \multicolumn{3}{c}{Inputs add} & \multicolumn{3}{c}{Image adds} \\
\cmidrule(lr){2-3} \cmidrule(lr){4-6} \cmidrule(l){7-9}
Tenth & 1st & 10th & 1st & 5th & 10th & 1st & 5th & 10th \\
\midrule
\multicolumn{9}{@{}l}{\textit{Gemma, MathVerse}} \\
$T = 1$ (main) & 0.66 & 0.55 & 0.25 & 0.03 & 0.00 & 0.10 & 0.01 & 0.00 \\
$T = 0.5$ & 1.29 & 1.29 & 0.57 & 0.05 & 0.01 & 0.22 & 0.03 & 0.00 \\
$T = 0.2$ & 1.74 & 1.89 & 0.88 & 0.07 & 0.00 & 0.38 & 0.04 & 0.00 \\
Sum & 1.94 & 1.97 & 1.14 & 0.08 & 0.01 & 0.58 & 0.05 & 0.00 \\
\midrule
\multicolumn{9}{@{}l}{\textit{Gemma, SciVerse}} \\
$T = 1$ (main) & 0.78 & 0.86 & 0.22 & 0.05 & 0.01 & 0.06 & 0.03 & 0.00 \\
$T = 0.5$ & 1.35 & 1.56 & 0.47 & 0.10 & 0.01 & 0.10 & 0.04 & 0.00 \\
$T = 0.2$ & 1.72 & 1.92 & 0.74 & 0.16 & 0.01 & 0.19 & 0.08 & 0.00 \\
Sum & 1.92 & 1.98 & 0.96 & 0.14 & 0.02 & 0.35 & 0.08 & 0.01 \\
\midrule
\multicolumn{9}{@{}l}{\textit{Qwen, MathVerse}} \\
$T = 1$ (main) & 0.48 & 0.80 & 0.20 & 0.02 & 0.01 & 0.07 & 0.01 & 0.00 \\
$T = 0.5$ & 1.19 & 1.60 & 0.57 & 0.03 & 0.01 & 0.20 & 0.02 & 0.00 \\
$T = 0.2$ & 1.83 & 1.96 & 1.06 & 0.02 & 0.00 & 0.41 & 0.01 & 0.00 \\
Sum & 1.95 & 1.98 & 1.10 & 0.03 & 0.00 & 0.52 & 0.02 & 0.00 \\
\midrule
\multicolumn{9}{@{}l}{\textit{Qwen, SciVerse}} \\
$T = 1$ (main) & 0.54 & 0.88 & 0.12 & 0.01 & 0.00 & 0.03 & 0.01 & 0.00 \\
$T = 0.5$ & 1.22 & 1.61 & 0.31 & 0.03 & 0.01 & 0.08 & 0.01 & 0.00 \\
$T = 0.2$ & 1.80 & 1.95 & 0.59 & 0.04 & 0.01 & 0.14 & 0.01 & 0.00 \\
Sum & 1.94 & 1.97 & 0.52 & 0.04 & 0.00 & 0.17 & 0.02 & 0.00 \\
\bottomrule
\end{tabular}
\caption{Next step under different scorings of the candidates, in bits. Joint: information in the joint prediction. Inputs add: $\Uni_{\{\Img,C\}} + \Syn$ for inputs vs.\ history. Image adds: $\Uni_{\Img} + \Syn$ for image vs.\ all text. $T$: temperature of the softmax over the mean token log-probabilities. Sum: summed log-probabilities. Values are means over random subsets of 100 observations.}
\label{tab:score}
\end{table}

\begin{figure*}[p]
\centering
\includegraphics[width=\textwidth]{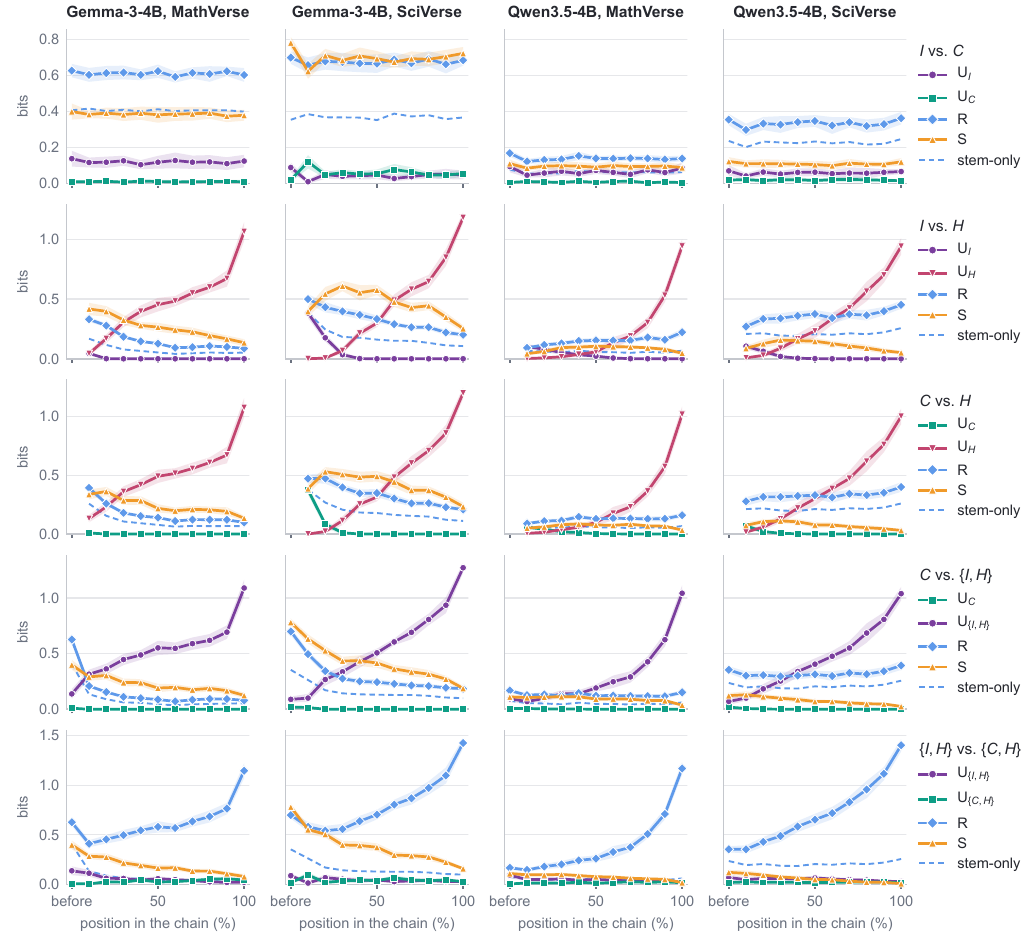}
\caption{Current answer along the chain for the remaining pairings, all versions together. Notation as in Figure~\ref{fig:answer}.}
\label{fig:app-answer}
\end{figure*}

\begin{figure*}[p]
\centering
\includegraphics[width=\textwidth]{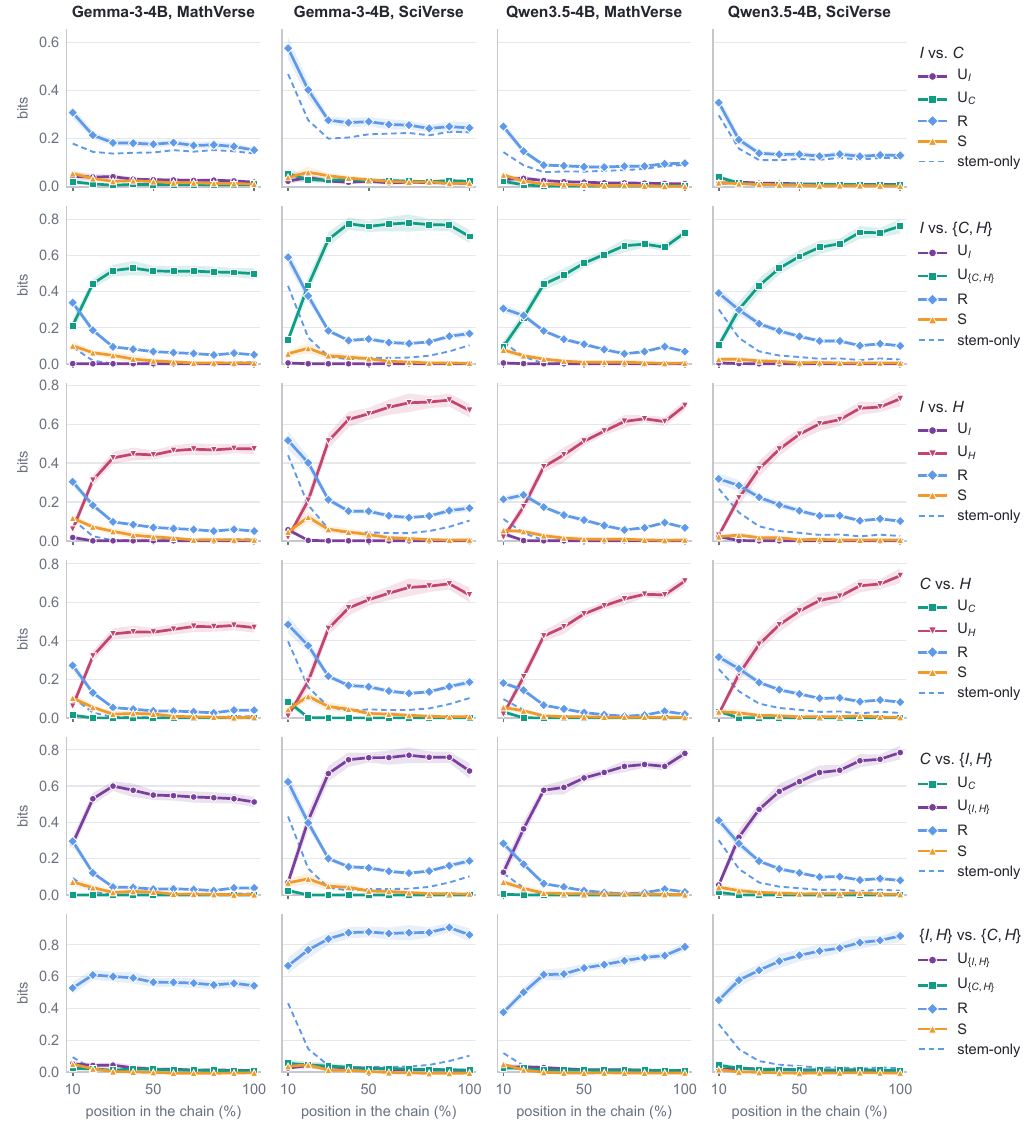}
\caption{Next step along the chain for the remaining pairings, all versions together. Notation as in Figure~\ref{fig:answer}.}
\label{fig:app-nextstep}
\end{figure*}

\begin{figure*}[p]
\centering
\includegraphics[width=\textwidth]{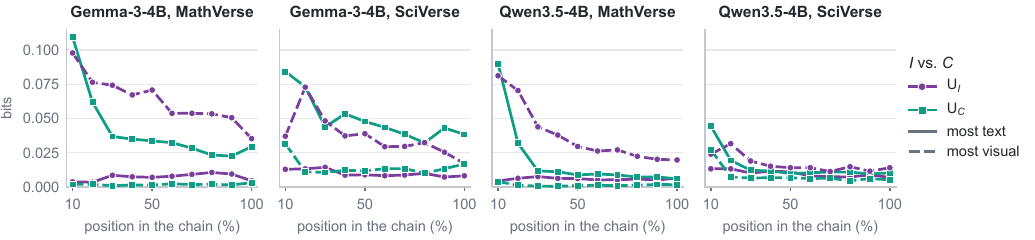}
\caption{Unique components of the next step for image vs.\ context in the most text-based version (Text Dominant, Knowledge-rich; solid) and the most image-based version (Vision Dominant, Vision-rich; dashed).}
\label{fig:app-versions}
\end{figure*}

\paragraph{All pairings.}
Figures~\ref{fig:app-answer} and~\ref{fig:app-nextstep} show the pairings that are not in the main text. For the current answer, image vs.\ context does not use the history, so its values vary along the chain only because the groups contain different chains. For $\{\Img,\Hst\}$ vs.\ $\{C,\Hst\}$, the history is part of both sources, so most of the information is redundant by construction.  Figure~\ref{fig:app-versions} shows the unique components of the next step for image vs.\ context by version: in the most text-based version, the context has more unique information overall; in the most image-based version, the image does.

\section{Source Disagreement between Steps and Answers}
\label{app:joint}

\subsection{Examples}
\label{app:cases}

\begin{figure*}[p]
\centering
\small
\setlength{\tabcolsep}{4pt}
\includegraphics[angle=90,width=\textwidth]{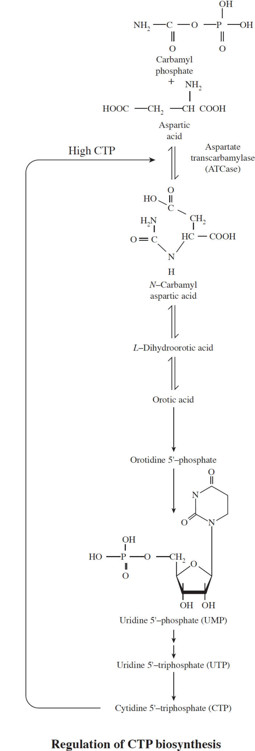}\\[6pt]
\begin{minipage}[c]{\textwidth}
SciVerse 382, Knowledge-rich\\
\textit{Context:} \dots\ begins with the \textbf{condensation} of two small molecules by the enzyme, aspartate transcarbamylase (ATCase).\\
\textit{Stem:} This enzymatic phenomenon is an example of \ A: transcription \ \textbf{B: feedback inhibition} \ C: dehydration synthesis \ D: photosynthesis\\[3pt]
\setlength{\tabcolsep}{3pt}%
\begin{tabular}{@{}rp{0.52\linewidth}rrccc@{}}
\toprule
 & & \multicolumn{2}{c}{Step: drop without} & \multicolumn{3}{c}{Answer before the step} \\
\cmidrule(lr){3-4} \cmidrule(l){5-7}
$k$ & Step written by the model & image & context & all & no img & no ctx \\
\midrule
2 & The diagram illustrates a pathway leading from aspartate and carbamoyl phosphate, \dots\ and ultimately to CTP. & \textbf{3.47} & 1.40 & C & C & \textbf{B} \\
3 & This process involves the condensation of two smaller molecules \dots & 0.08 & \textbf{1.08} & C & C & \textbf{B} \\
4 & This is the hallmark of dehydration synthesis. \dots & 0.05 & 0.05 & C & C & C \\
6 & \dots\ the diagram itself doesn't depict this regulatory mechanism. & \textbf{0.82} & 0.02 & C & C & C \\
\bottomrule
\end{tabular}
\end{minipage}
\caption{The step describes the image, and the answer depends on the context. For readability, the picture is rotated counterclockwise by 90$^\circ$. The arrow labeled ``High CTP'' in the lower part of the picture shows that the end product CTP feeds back to the first reaction. Step: drop in the log-probability per token of the step (nats) when the image or the context is removed while the history stays visible; the larger one is in bold if it exceeds 0.5. Answer: the most probable option before the step is written, with all sources visible, with the image removed, and with the context removed; options that differ from ``all'' are in bold. The correct option is in bold. Steps 1, 5, 7, and 8 are omitted. Model: Gemma. Picture and question from SciVerse.}
\label{fig:case-context}
\end{figure*}

\begin{figure*}[p]
\centering
\small
\setlength{\tabcolsep}{4pt}
\begin{minipage}[c]{0.31\textwidth}
\centering
\includegraphics[width=\linewidth]{figures/cases/1105_KR.png}
\end{minipage}\hfill
\begin{minipage}[c]{0.66\textwidth}
SciVerse 1105, Knowledge-rich\\
\textit{Context:} When an object stops its forward motion, its velocity becomes zero. Given the graph of the velocity vs.\ time of a duck \dots\\
\textit{Stem:} At what point did the duck stop its forward motion? \ A: A \ B: B \ C: C \ \textbf{D: D}\\[3pt]
\setlength{\tabcolsep}{3pt}%
\begin{tabular}{@{}rp{0.335\linewidth}rrccc@{}}
\toprule
 & & \multicolumn{2}{c}{Step: drop without} & \multicolumn{3}{c}{Answer before the step} \\
\cmidrule(lr){3-4} \cmidrule(l){5-7}
$k$ & Step written by the model & image & context & all & no img & no ctx \\
\midrule
2 & \dots\ The question states that velocity becomes zero when an object stops moving forward. & 0.36 & \textbf{1.78} & D & \textbf{B} & D \\
3 & We need to find the point on the graph where the velocity line crosses the x-axis \dots & 0.14 & 0.13 & D & \textbf{B} & D \\
4 & Looking at the graph, the velocity line crosses the x-axis at point D. & 0.16 & 0.03 & D & \textbf{B} & D \\
5 & Answer: D & -- & -- & D & D & D \\
\bottomrule
\end{tabular}
\end{minipage}
\caption{The step cites the context, and the answer depends on the image. The curve reaches a velocity of zero only at point D. The columns have the same meaning as in Figure~\ref{fig:case-context}, and step 1 is omitted. Model: Gemma. Picture and question from SciVerse.}
\label{fig:case-image}
\end{figure*}

The four examples below were selected using the strictest criterion in Appendix~\ref{app:joint-stats}. They illustrate the phenomenon rather than its prevalence.

\paragraph{Image-based step, context-dependent answer.} In Figure~\ref{fig:case-context}, removing the image lowers the log-probability of the second step by 3.47 nats per token, compared with 1.40 without the context. Yet only context removal changes the most probable answer, from C to the correct option B. The step describes the metabolic pathway but misses the feedback arrow from CTP to the first reaction. After the third step repeats the context's ``condensation'' clue, removing the context no longer changes the answer. The sixth step still draws on the image (a drop of 0.82 nats) but incorrectly denies that the figure depicts the feedback mechanism.

\paragraph{Context-based step, image-dependent answer.} In Figure~\ref{fig:case-image}, the second step restates the context's rule that stopping corresponds to zero velocity (drops of 1.78 nats without the context and 0.36 without the image). Only image removal changes the answer, from D to B. The most probable answer becomes insensitive to image removal once the fourth step identifies point D.

\paragraph{Other examples.} In SciVerse 839 (Knowledge-rich), Gemma describes the depicted cell differentiation pathway (drops of 2.40 nats without the image and 0.48 without the context), but only context removal changes the correct answer from Pax5 to Bcl-6. In SciVerse 921 (Vision-rich), Qwen quotes the problem (drops of 2.31 nats without the context and 0.05 without the image), while the probability of the correct answer falls from 0.67 to 0.28 without the image and to 0.46 without the context.

\subsection{Statistics}
\label{app:joint-stats}

We quantify the disagreement illustrated in Section~\ref{sec:joint} by pairing each step $s_k$ with the current answer before it is written, so both targets share the same history. We compare the relative roles of the sources, not the information values across targets.

\paragraph{Different dominant components.} For inputs vs.\ history, $\Uni_{\Hst}$ dominates next-step discriminability from the third tenth onward in all four runs, but dominates the current answer only from the sixth tenth in Gemma on MathVerse and from the eighth or ninth in the other runs. Before then, the answer is dominated mainly by $\Syn$ in Gemma and by $\Uni_{\{\Img,C\}}$ or $\Red$ in Qwen. In the middle third, removing both inputs changes only the answer for 26.5--40.0\% of steps, but only the selected next step for at most 2.3\% (Table~\ref{tab:joint}). This asymmetry partly reflects the ease of recognizing steps among cross-problem distractors (Section~\ref{sec:answer}).

\paragraph{Opposite main sources.} With the history visible, we measure each source's contribution to the step by the drop in its mean token log-probability upon source removal, independently of the distractors, and its contribution to the answer by the Jensen--Shannon divergence between the full and ablated predictions. A source is dominant if its contribution exceeds the corresponding threshold (0.1 nats or 0.02 bits) and is at least twice the other source's. Both targets have a dominant source in 16--27\% of steps. Their sources are opposite in 22--28\% of these cases (4--7\% of all steps), compared with 37--47\% among steps with two dominant sources after shuffling answers within each benchmark version and position tenth. Thus, the sources are associated but need not coincide.

The controlled benchmark confirms that the decomposition can recover opposite sources. In the \textsc{img} set, where only the image gives the answer, 79 steps state text-only content. For image vs.\ context with the history visible to both, the next-step unique components are $\Uni_C=0.27$ and $\Uni_{\Img}=0.00$ bits, while the current-answer components are $\Uni_C=0.00$ and $\Uni_{\Img}=0.65$ bits, consistent with the known sources.

\paragraph{Example selection.} The strictest criterion additionally requires that only removal of the answer's dominant source changes the most probable option, both before and after the step, and that the option-letter probabilities sum to at least 0.5. This criterion is met by 0.57\% and 0.84\% of steps in Gemma and 0.41\% and 0.24\% in Qwen (MathVerse and SciVerse, respectively). All four examples in Appendix~\ref{app:cases} meet it. In Figure~\ref{fig:case-context}, removing both inputs yields B before step 2 but A before step 3; the B obtained by removing the context therefore cannot be attributed to the image alone.

\begin{table}[t]
\centering
\footnotesize
\setlength{\tabcolsep}{3.2pt}
\setlength{\tabcolsep}{3pt}%
\begin{tabular}{@{}lrrrrrrr@{}}
\toprule
 & \multicolumn{2}{c}{First third} & \multicolumn{2}{c}{Second third} & \multicolumn{2}{c}{Last third} & Opposite \\
\cmidrule(lr){2-3} \cmidrule(lr){4-5} \cmidrule(lr){6-7}
 & step & ans. & step & ans. & step & ans. & sources \\
\midrule
\multicolumn{8}{@{}l}{\textit{Gemma}} \\
MathVerse & 8.8 & 33.1 & 1.1 & 30.6 & 0.3 & 24.6 & 22.0 \\
SciVerse & 9.7 & 34.3 & 2.3 & 31.0 & 0.6 & 22.4 & 27.7 \\
\midrule
\multicolumn{8}{@{}l}{\textit{Qwen}} \\
MathVerse & 7.5 & 38.9 & 0.4 & 40.0 & 0.1 & 29.7 & 23.3 \\
SciVerse & 5.2 & 34.7 & 0.7 & 26.5 & 0.3 & 15.1 & 22.8 \\
\bottomrule
\end{tabular}
\caption{The two targets on the same step, in \%. Step / ans.: share of the steps for which only the choice of the next step changes, or only the current answer changes, when the image and the context are removed while the history stays visible. Opposite sources: among the steps for which both targets have a clear main source, the share for which one is mainly the image and the other mainly the context. The 95\% bootstrap intervals over chains are within $\pm$2 percentage points.}
\label{tab:joint}
\end{table}

\section{Instance-level Gains and Attribution}
\label{app:gradcam}

\begin{figure*}[t]
\centering
\includegraphics[width=\textwidth]{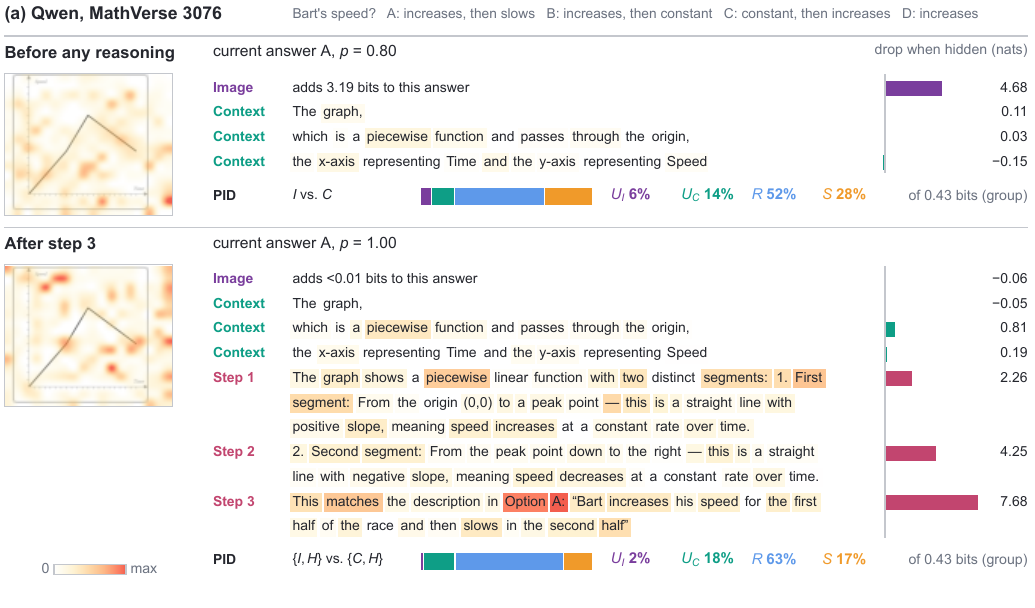}
\caption{Example (a), Qwen on MathVerse, in the same format as Figure~\ref{fig:gradcam}. The correct option is A. Picture and question from MathVerse.}
\label{fig:app-gradcam}
\end{figure*}

\begin{figure*}[p]
\centering
\includegraphics[width=\textwidth]{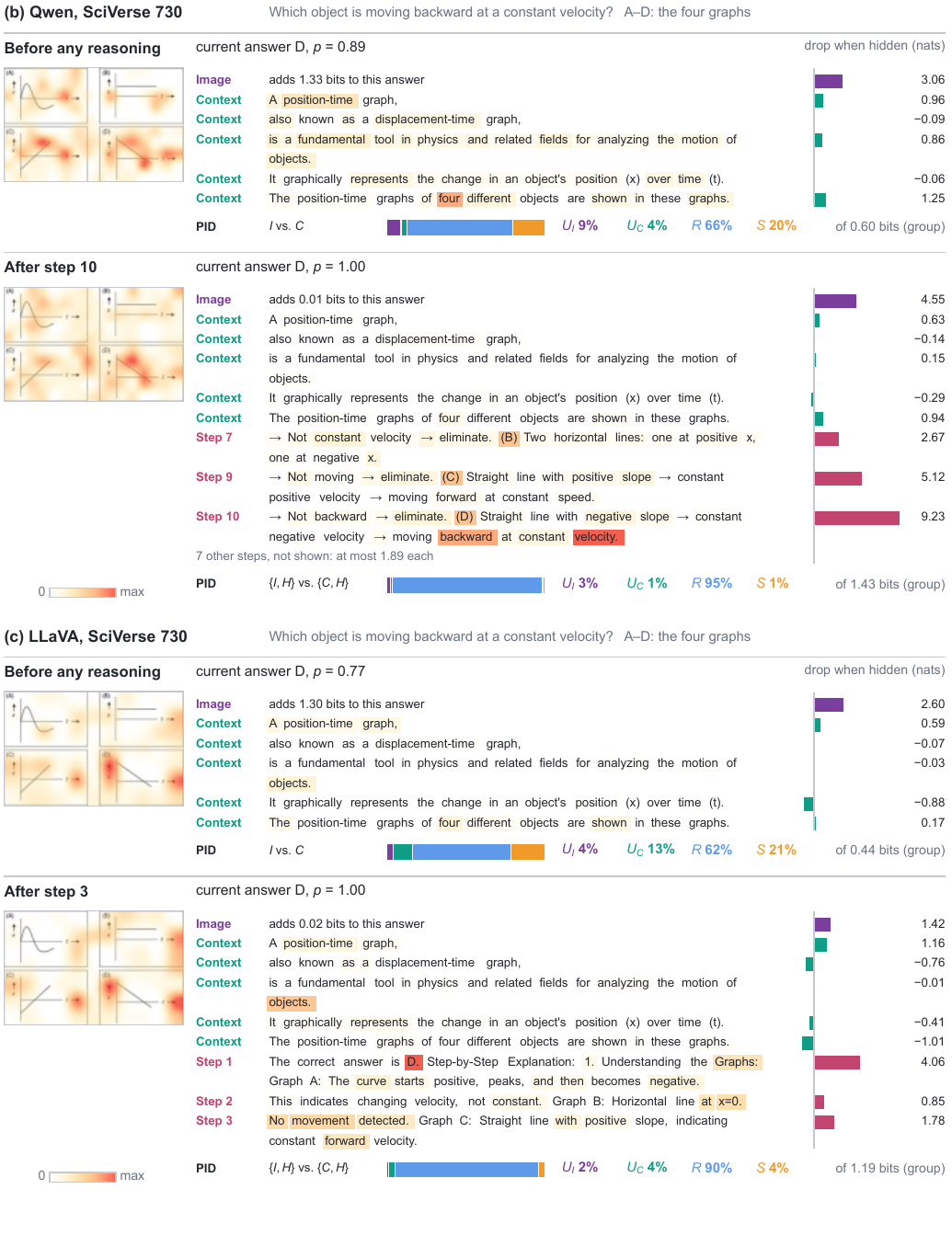}
\caption{Examples of the same problem in Qwen (b) and LLaVA (c), in the same format as Figure~\ref{fig:gradcam}. The correct option is D. After the tenth step, (b) shows only the three steps with the largest effect. Picture and question from SciVerse.}
\label{fig:app-gradcam2}
\end{figure*}

\paragraph{Definition of the gain.}
For an observation $a$, let $P_{12}(y \mid a)$ be the prediction with all sources visible and $q_2(y \mid a)$ the fitted prediction without the image (Eq.~\ref{eq:fitted}, with $\mathcal{S}_2 = \{C, \Hst\}$). We define the image gain as
\begin{equation}
  \label{eq:gain}
  D_{\Img}(a) = \sum_{y} P_{12}(y \mid a) \log_2 \frac{P_{12}(y \mid a)}{q_2(y \mid a)}.
\end{equation}
Let $X_1 = \{\Img, \Hst\}$ and $X_2 = \{C, \Hst\}$. The mean gain over the $N$ observations of a group is the right-hand side of Eq.~\ref{eq:kl} with $i=1$ and $j=2$, so by Proposition~\ref{prop:kl},
\begin{equation*}
  \frac{1}{N} \sum_a D_{\Img}(a) = \Uni_1 + \Syn + e_2.
\end{equation*}
When the fitted map attains the minimum of Eq.~\ref{eq:fit} on the same $N$ observations, $e_2 = 0$ by Corollary~\ref{cor:source}(ii), and the mean gain equals $\Uni_1 + \Syn$.
This equality does not require calibration. Exchanging $\Img$ and $C$ gives the context gain.

With out-of-fold fitting and PID on subsets of 100 observations, the equality is approximate. Across 384 comparisons covering all three models, both benchmarks, both sources, versions, and position groups, the mean absolute difference per source and run is 0.003--0.009 bits (maximum 0.027), and the correlation is at least 0.991. The gain is non-negative for each observation, but its separation into unique information and synergy is defined only at the group level. In Gemma and Qwen, 70--78\% of observations have an image gain below half or above twice their group mean.

\paragraph{Steps that refer to the image.}
In Gemma and Qwen, the image gain for the current answer before an image-referring step is at most 0.05 bits for 48--68\% of such steps in the last third of the chain, compared with 12--42\% in the first third. We identify these steps as in Section~\ref{sec:imagesteps}, excluding the last step of each chain.

\paragraph{Computation of the heat maps.}
We apply Grad-CAM to the image features entering the language model, i.e., the features replaced with noise during image removal. The target is the log-odds of the most probable option under the full input against the other options, evaluated at the decoding step where the probability of the option letters is most concentrated. Channel weights are gradients of this target with respect to the image features, averaged over image tokens; the heat map is the positive part of their weighted sum of features. Each forward pass is checked against the predictions used in the main analysis.

\paragraph{Text spans.}
For text, gradient-times-input attribution (the positive part of the inner product of the gradient and the input embedding) is difficult to interpret: about half of the ten highest-scoring tokens at each position are punctuation, symbols, or function words. We instead split the context into clauses at punctuation and the history into steps, then mask each span separately while preserving position indices, using the same procedure as history removal. For the image, we replace all its features with noise. We measure the resulting drop in the log-odds of the current answer. Word colors in Figure~\ref{fig:gradcam} use the same procedure on space-separated words; negative drops are not colored.

Occlusion effects are conditional on all other spans remaining visible and are not additive. Redundant spans may therefore receive small scores, and masking a word may have a larger effect than masking its sentence (e.g., 1.38 vs.\ 0.15 nats for ``45$^\circ$''). Word colors serve only to locate influential text; the bars report effects of the whole spans and image.

\paragraph{How to read the figures.}
In Figures~\ref{fig:gradcam}, \ref{fig:app-gradcam}, and~\ref{fig:app-gradcam2}, the stem and options remain visible and $p$ denotes the probability of the current answer among the four options. Image and text colors are normalized separately at each position (by their respective maxima, with a minimum denominator of 1 nat for words); only the bars are comparable across modalities. Negative bars indicate that hiding the corresponding input increases the log-odds of the current answer. The PID row shows group-level shares and the total joint information at its right end. For LLaVA, post-reasoning PID pools all positions with nonempty history within the same benchmark version. The stem and options are abridged, and Markdown symbols and line breaks are omitted, although masking these can also lower log-odds (by up to 1.99 nats).

\paragraph{Selection of the examples.}
Candidate chains must have a correct final answer and satisfy the following conditions: before reasoning, image gain is at least 0.5 bits and image removal makes the answer wrong; at a later position, image gain is at most 0.05 bits and the answer remains correct. At both positions, the probabilities of the option letters sum to at least 0.5. The context must contain at least five words, and the stem must not start mid-sentence. We use the first qualifying later position. These criteria select 33/133 chains (MathVerse/SciVerse) for Gemma, 37/112 for Qwen, and 25/31 for LLaVA. The gain decrease is thus selected by design; its overall trend is reported in Section~\ref{sec:answer}.

Before computing heat maps, we manually selected one problem per model and benchmark with an easily recognizable key image region. SciVerse 730 qualifies for all three models; no MathVerse problem does. We computed heat maps for Qwen and LLaVA; among these four, we selected the example with the clearest localization for Figure~\ref{fig:gradcam}. These examples illustrate the method rather than the prevalence of the phenomenon or typical heat map quality.

\paragraph{Heat maps in the examples.}
Localization varies across examples. Figure~\ref{fig:gradcam} highlights the 45$^\circ$ angle at both positions; LLaVA prefers C with the stem alone, B with the context, and C again with the image. Example (a) in Figure~\ref{fig:app-gradcam} has no clear hot spot. In Figure~\ref{fig:app-gradcam2}, (b) highlights the slanted line of graph D after reasoning but is diffuse before it, whereas (c) highlights the vertical axis of D as well as parts of the image boundary.

\paragraph{Deletion test.}
For each Qwen and LLaVA run, we randomly sample 200 chains with image gain of at least 0.5 bits and take one qualifying position per chain. We compare log-odds drops after replacing the highest-scoring, lowest-scoring, or a random 20\% of image tokens with the same noise used for image removal. Ties are broken randomly. We exclude 8--27 positions per run where the prediction differs from the original reading by more than 0.15 nats; including them does not change the conclusions.

Table~\ref{tab:deletion} shows that top-20\% deletion causes a larger mean drop than random deletion in all four runs (95\% intervals exclude zero). However, top-20\% deletion accounts for only 22--27\% of the full-image drop, compared with 9--14\% for random deletion, and outperforms random deletion at only 55--70\% of positions. The heat maps are thus supported on average, not necessarily for individual problems.

Before reasoning, top-20\% vs.\ random deletion gives drops of 2.68 vs.\ 0.30 nats in Figure~\ref{fig:gradcam}, 0.48 vs.\ 0.16 in Figure~\ref{fig:app-gradcam} (a), and 0.69 vs.\ 0.02 in Figure~\ref{fig:app-gradcam2} (c). For (b), small numerical changes in the heat map give top-20\% drops of 0.18, 0.27, and 0.48 nats across three runs, against 0.27 for random deletion, so the pre-reasoning heat map is not supported. After the second step in Figure~\ref{fig:gradcam}, the top-20\%, random-20\%, and full-image drops are $-0.19$, $0.32$, and $-0.53$ nats, respectively, consistent with the negligible image gain.

\begin{table}[t]
\centering
\small
\setlength{\tabcolsep}{2.3pt}%
\begin{tabular}{@{}lrccccl@{}}
\toprule
 & $n$ & High & Rand. & Low & All & High $-$ rand. \\
\midrule
Qwen, MV & 192 & 0.52 & 0.21 & 0.11 & 1.96 & 0.31 [0.20, 0.42] \\
Qwen, SV & 187 & 0.45 & 0.24 & 0.31 & 2.04 & 0.20 [0.10, 0.31] \\
LLaVA, MV & 173 & 0.61 & 0.23 & 0.28 & 2.56 & 0.38 [0.23, 0.53] \\
LLaVA, SV & 173 & 0.58 & 0.30 & 0.17 & 2.17 & 0.27 [0.13, 0.42] \\
\bottomrule
\end{tabular}
\caption{Deletion test: average drop in the log-odds of the current answer (nats) after 20\% or all of the image tokens are replaced with noise. Brackets give the 95\% bootstrap intervals from resampling over positions. MV: MathVerse; SV: SciVerse.}
\label{tab:deletion}
\end{table}

\paragraph{Text occlusion results.}
At the later position in all four examples, the largest occlusion effect comes from the step stating the key judgment or conclusion: step 2 in Figure~\ref{fig:gradcam} (7.19 nats), step 3 in Figure~\ref{fig:app-gradcam} (a) (7.68), and steps 10 and 1 in Figure~\ref{fig:app-gradcam2} (b) and (c) (9.23 and 4.06). In (a)--(c), the most influential words express the conclusion (``Option A'', ``backward'' and ``velocity'', and ``D'', respectively). Before reasoning in these three examples, no word causes a drop of 1 nat or more, while image removal causes a drop of 2.60--4.68 nats. Retaining only the key step and the stem gives correct-option probabilities of 1.00, 1.00, 0.95, and 0.95 in the four examples, respectively.

\paragraph{Group-level and instance-level information.}
A negligible group-level unique component does not imply identical source contents or identical predictions on each problem. Before reasoning in Figure~\ref{fig:gradcam}, $\Uni_{\Img}$ is at most 0.001 bits across the 20 subsets of LLaVA's 663 Text Dominant problems. Nevertheless, for 11.8\% of the problems, only the image-only prediction agrees in its most probable option with the joint prediction; for 31.4\%, only the context-only prediction agrees. The share of $\Uni_{\Img}$ is 2\%, 6\%, and 56\% in Text Lite, Vision Intensive, and Vision Dominant, respectively.

Replacing $q_2$ in Eq.~\ref{eq:gain} with the fitted prediction without history gives the history gain, corresponding to $\{\Img,C\}$ vs.\ $\Hst$. After step 2 in Figure~\ref{fig:gradcam}, history adds 0.44 bits for this problem, whereas the inputs add less than 0.01 bits. In the corresponding group, history-unique information accounts for 20\% (0.23 bits), input-unique information for 1\% (0.01 bits), redundancy for 49\%, and synergy for 30\% of the joint information, consistent with Section~\ref{sec:answer}.

In the groups corresponding to (a)--(c), the image-side share ($\Uni_{\Img}+\Syn$) falls from 34\% to 19\%, 30\% to 4\%, and 25\% to 6\%, respectively; $\Red$ rises from 52\% to 63\%, 66\% to 95\%, and 62\% to 90\%, partly because history is shared by the two source sets after reasoning. These shares characterize the allocation of information within groups, not absolute amounts or the PID of individual image regions or words.

\paragraph{Scope.}
Gains and PID cover all three models; heat maps, text occlusion, and deletion tests cover only Qwen and LLaVA.

\end{document}

%% file: macros.tex
\newcommand{\MI}{\mathrm{I}}                 
\newcommand{\Red}{\mathrm{R}}                
\newcommand{\Uni}{\mathrm{U}}                
\newcommand{\Syn}{\mathrm{S}}                
\DeclareMathOperator*{\argmin}{arg\,min}

\newcommand{\Img}{I}                         
\newcommand{\Hst}{H}                         
\newcommand{\Yans}{Y^{\mathrm{ans}}}         
\newcommand{\Ystep}{Y^{\mathrm{step}}}       